\PassOptionsToPackage{table}{xcolor}
\documentclass[10pt,logo]{hitsztechreport}
\usepackage[numbers,sort&compress]{natbib}
\usepackage{multirow,placeins,pgf-pie,wrapfig,float,algorithm,algpseudocode,makecell}
\usepackage{needspace}
\usepackage[noabbrev,nameinlink]{cleveref}
\newcommand{\paraheading}[1]{\par\addvspace{6pt}\noindent\textbf{#1.}\enspace}
\newcommand{\topparaheading}[1]{\paraheading{#1}}

\usepackage{adjustbox}

\makeatletter
\renewcommand\AB@affilsepx{\protect\\\protect\Affilfont}
\makeatother
\renewcommand\Affilfont{\normalfont\fontsize{9}{11}\selectfont}
\title{GRIPWorld: Interaction-Aware Robot World Modeling with Single-Pass Geometric Guidance}
\author[1]{Bin Han}
\author[1,2]{Zhexin Zhang}
\author[1]{Zhixin Wu}
\author[1,\ensuremath{\dagger}]{Yangyang Xu}
\author[1]{Jun Yu}
\affil[1]{Harbin Institute of Technology, Shenzhen}
\affil[2]{Hangzhou Dianzi University}
\renewcommand{\reportshorttitle}{GRIPWorld: Interaction-Aware Robot World Modeling}
\correspondingauthor{Yangyang Xu}
\paperurl{}
\hypersetup{pdftitle={GRIPWorld: Interaction-Aware Robot World Modeling with Single-Pass Geometric Guidance},pdfauthor={Bin Han, Zhexin Zhang, Zhixin Wu, Yangyang Xu, Jun Yu}}
\fancypagestyle{firststyle}{\fancyhf{}\fancyhead[L]{\includegraphics[height=14mm]{\institutionlogo}}\fancyhead[R]{}}
\let\originalmaketitle\maketitle
\renewcommand{\maketitle}{\originalmaketitle\vspace{-13pt}{\noindent\small\textsuperscript{\ensuremath{\dagger}}Corresponding author: Yangyang Xu.\par}{\noindent\color{HITBlue}\small\ttfamily\href{https://GenerativeIntelligence-HITSZ.github.io/GRIPWorld/}{https://GenerativeIntelligence-HITSZ.github.io/GRIPWorld/}\par}\vspace{7pt}}

\begin{document}
\maketitle
\noindent{\headingfont Abstract}\par\vspace{4pt}
{\small Action-conditioned world models offer a promising route to simulating robot interactions for policy evaluation and learning. However, RGB-centric prediction learns spatial structure implicitly, while explicit geometry generation introduces additional denoising, and scene-wide objectives do not explicitly prioritize manipulation-critical regions. To address these challenges, we propose GRIPWorld, an interaction-aware robot world model with single-pass geometric guidance. An action-conditioned depth-prediction branch learns future scene structure and provides intermediate features in a single forward pass per prediction window, guiding RGB denoising without sampling a complete future-depth sequence. Targeted interaction-region supervision further shapes these conditioning features to retain manipulation-relevant local information. Experiments demonstrate improved visual fidelity, spatial consistency, and local interaction quality in predicted robot videos. Real-world experiments further demonstrate the model's utility for policy evaluation and policy improvement through synthetic data augmentation.
\par}

\providecommand{\introchanged}[1]{#1}
\renewcommand{\introchanged}[1]{#1}

\section{Introduction}
\label{sec:intro}

\begin{wrapfigure}{r}{.48\textwidth}
    \centering
\captionsetup{font=footnotesize,skip=5pt}
    \includegraphics[width=\linewidth]{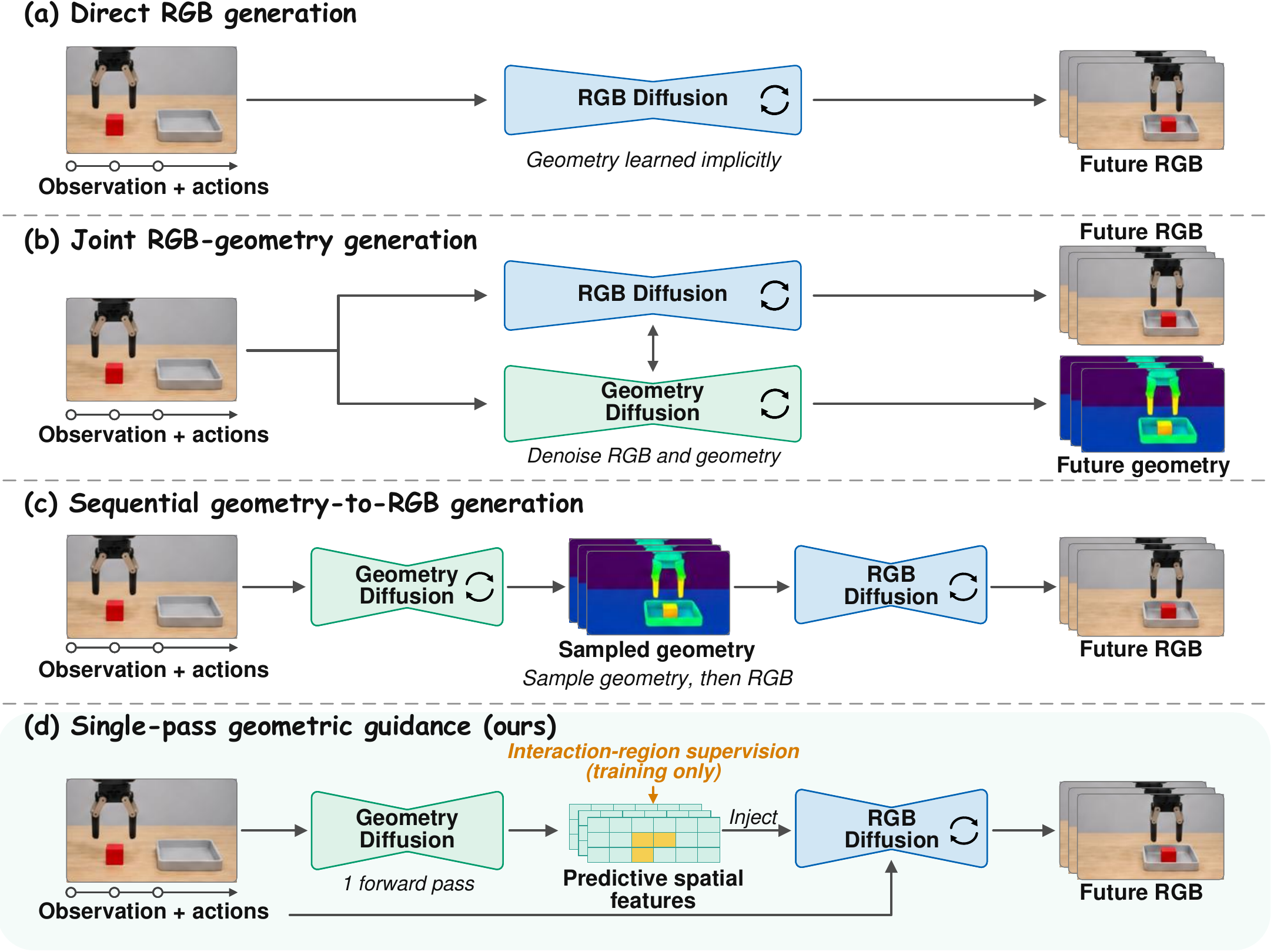}
    \caption{
    \textbf{Representative paradigms for action-conditioned robot world modeling.}
    (a) Direct RGB generation learns future geometry implicitly, while (b) joint and (c) sequential generation explicitly sample geometry alongside or before RGB.
    (d) GRIPWorld produces predictive spatial features through a single forward pass of a depth-prediction branch, without sampling a complete future-depth sequence.
    Computed once per prediction window, these features guide all RGB denoising steps.
    Training-only interaction-region supervision encourages the same conditioning features to encode manipulation-relevant local information.
    }
    \label{fig:teaser}
\end{wrapfigure}
Recent advances in embodied intelligence have substantially expanded the capabilities of general-purpose robot manipulation.
Vision-language-action (VLA) models, exemplified by RT-2~\cite{zitkovich2023rt2}, OpenVLA~\cite{kim2025openvla}, and $\pi_0$~\cite{black2025pi0}, translate visual observations and language instructions into robot actions.
Complementarily, world-action models (WAMs), exemplified by WorldVLA~\cite{cen2025worldvla} and DreamZero~\cite{ye2026dreamzero}, jointly model future visual observations and robot actions to support policy learning and control.
Despite this progress, training, evaluating, and improving robotic policies still require costly interactions with the physical world.
Action-conditioned world models offer a promising route toward learned world simulation.
Given visual history and prescribed controls, they predict future observations, supporting policy evaluation through imagined rollouts and providing synthetic experience for policy learning~\cite{quevedo2026worldgym,jang2025dreamgen,bwm2026bwm}.

Pretrained video generators~\cite{brooks2024sora,yang2025cogvideox,wan2025wan,minimax2026h3} provide appearance and motion priors for action-conditioned world modeling. 
Building on these priors, IRASim~\cite{zhu2025irasim} improves action-video alignment through frame-level conditioning, while HMA~\cite{wang2025hma} models heterogeneous action-video dynamics across robot embodiments. 
To support sustained interaction, Ctrl-World~\cite{guo2026ctrlworld} combines joint multi-view prediction with pose-conditioned memory, and BWM~\cite{bwm2026bwm} integrates initial-environment guidance, recent visual history, and aligned action chunks. 
As shown in~\cref{fig:teaser}(a), these designs map the action to videos directly. 
While they improve action alignment and rollout continuity, future spatial structure is still learned implicitly with appearance through RGB prediction.

Geometry can ease this burden by providing structural cues for contact and visibility.
GEM-4D~\cite{zhou2026gem4d} and DreamX-Phi~\cite{team2026dreamxphi} strengthen geometric representations through training-time supervision without an additional geometry branch at inference, although future structure is not explicitly predicted to guide RGB synthesis. 
DepthWorld~\cite{bardhan2026depthworld}, RoboStereo~\cite{zhang2026robostereo}, and CausalWM~\cite{xu2026causalwm} instead incorporate depth or pointmaps into joint or sequential generation, making geometry explicit at the cost of denoising additional spatial variables (see~\cref{fig:teaser}(b) and (c)). 
Complementarily, DreamX-Phi~\cite{team2026dreamxphi} and DeltaWorld~\cite{hou2026deltaworld} use object-focused or interaction-aware supervision to emphasize localized action effects. 
These efforts highlight that learning scene-level geometry does not by itself ensure that predictive representations retain manipulation-relevant local information.

Despite these advances, modeling the world through RGB prediction leaves future spatial structure and its evolution to be learned implicitly alongside visual appearance.
Explicit geometry provides a more structured representation of these changes, but generating complete geometric outputs introduces additional denoising.
Building on these considerations, we formulate two complementary challenges for action-conditioned world models:
\romannumeral1) \emph{leveraging predictive geometry for RGB generation with limited additional inference cost}, and
\romannumeral2) \emph{faithfully capturing localized object responses to robot actions}.
To address these challenges, we propose \emph{GRIPWorld} (\emph{G}eometry-guided \emph{R}obot \emph{I}nteraction \emph{P}rediction), an action-conditioned world model with single-pass geometric guidance and targeted interaction-region supervision (see~\cref{fig:teaser}(d)).

Our central idea is to learn interaction-aware representations of future geometry and use them as conditions for RGB generation, without requiring a complete future-depth sample.
Specifically, a dedicated depth-prediction branch learns future scene structure from current observation and prescribed robot controls.
Supervision from future depth encourages this branch's intermediate features to encode spatial structure for RGB conditioning.
At inference, the depth branch is evaluated once at the initial noise level for each prediction window. 
Its intermediate spatiotemporal features are supplied to the RGB generator and reused throughout denoising, without sampling or decoding a complete future depth sequence.
During training, we further supervise the initial-noise spatial features supplied to the RGB generator with an auxiliary interaction-region prediction objective, encouraging them to retain manipulation-relevant local information alongside scene-level structure.
Future depth and interaction-region targets are required only for training.
Experiments demonstrate that GRIPWorld improves visual fidelity, spatial consistency, and local interaction quality in predicted robot videos.
Real-world experiments further demonstrate its utility for evaluating policy performance and improving robot policies through synthetic data augmentation.

Our main contributions are threefold:
\begin{itemize}

\item We introduce \emph{GRIPWorld}, an action-conditioned robot world model built around interaction-aware predictive geometry.
Our formulation brings together two complementary requirements: providing geometric guidance with limited additional inference cost and preserving localized information about robot--object interactions.

\item We develop a single-pass geometric guidance mechanism that conditions RGB denoising on predictive depth features without complete depth sampling.
Interaction-region supervision shapes these conditioning features to retain manipulation-relevant local information.

\item Experiments demonstrate improved visual fidelity, spatial consistency, and prediction quality in robot--object interaction regions.
Real-world experiments further demonstrate the model's utility for policy evaluation and policy improvement through synthetic data augmentation.

\end{itemize}
\section{Related Work}
\label{sec:related}

\providecommand{\rwchanged}[1]{#1}
\renewcommand{\rwchanged}[1]{\textcolor{blue}{#1}}

\topparaheading{Action-conditioned World Models}
Action-conditioned world models predict how scenes evolve under prescribed robot controls, providing visual simulations for policy evaluation and learning.
Progress in video generation has supplied transferable appearance and dynamics priors through models such as Wan, with robot-action-conditioned Cosmos-Predict2.5 further demonstrating their use in embodied scene prediction~\cite{wan2025wan,ali2025cosmospredict}.
HMA and IRASim model action--video dynamics through heterogeneous masked autoregression and fine-grained frame-level conditioning, respectively~\cite{wang2025hma,zhu2025irasim}.
Ctrl-World and BWM use history-conditioned video prediction to support sustained interaction with robot policies~\cite{guo2026ctrlworld,bwm2026bwm}.
Such predictive capabilities support policy evaluation by relating performance in imagined rollouts to reference environments~\cite{li2025worldeval,quevedo2026worldgym,team2026gigaworld1}, and policy improvement through data augmentation or reinforcement-learning-based post-training~\cite{guo2026ctrlworld,bwm2026bwm,jiang2026wovr}.
Complementary data engines, including DreamGen and GigaWorld-0, use generative models to expand the experience available for policy training~\cite{jang2025dreamgen,team2025gigaworld0}.

These applications motivate predictive representations that capture both future scene structure and localized action effects.

\paraheading{Geometry and Interaction-aware Modeling}
Explicit geometry offers spatial supervision beyond RGB prediction.

Geometry Forcing aligns video features with geometric representations, and GEM-4D distills representations from a geometry foundation model into the video backbone during training~\cite{wu2026geometryforcing,zhou2026gem4d}.
In world--action modeling, WAM4D uses training-time future-depth readouts to strengthen spatial representations for action prediction~\cite{li2026wam4d}.
DreamX-Phi likewise uses auxiliary depth prediction to strengthen shared representations during training, while its RGB pathway does not consume depth-branch features~\cite{team2026dreamxphi}.
Robot rendering, depth-aware control, and kinematically specified pointmaps also provide structured conditions for predicting scene evolution~\cite{kim2026robotfactored,xu2026kinema4d}.
Other approaches explicitly generate future geometry: DepthWorld jointly predicts RGB and depth, and RoboStereo couples RGB and pointmap DiTs through bidirectional cross-attention~\cite{bardhan2026depthworld,zhang2026robostereo}.
CausalWM sequentially generates intermediate streams, including flow and pointmaps, before RGB synthesis~\cite{xu2026causalwm}.
These joint or sequential formulations make future geometry explicit, but require denoising spatial variables in addition to RGB.

Our approach learns predictive depth features that guide RGB denoising through a single depth-branch forward pass, without sampling a complete future-depth sequence.

Alongside scene structure, manipulation requires sensitivity to local changes that occupy only a small part of the image.
DreamX-Phi uses object masks to reweight RGB prediction errors and teacher-based feature supervision to preserve object consistency~\cite{team2026dreamxphi}.
MaskWAM incorporates mask prompting and future-mask prediction into a world--action model for object grounding, while DeltaWorld uses counterfactual interaction regions to emphasize latent-increment prediction errors~\cite{yu2026maskwam,hou2026deltaworld}.
These objectives emphasize localized action effects that scene-wide visual or geometric losses do not explicitly prioritize.

Our approach applies interaction-region supervision to the predictive depth features that guide RGB generation, encouraging them to retain manipulation-relevant local information.

\providecommand{\methodchanged}[1]{#1}
\renewcommand{\methodchanged}[1]{#1}

\section{Method}
\label{sec:method}

\begin{figure}[t]
    \centering
    \includegraphics[width=\textwidth]{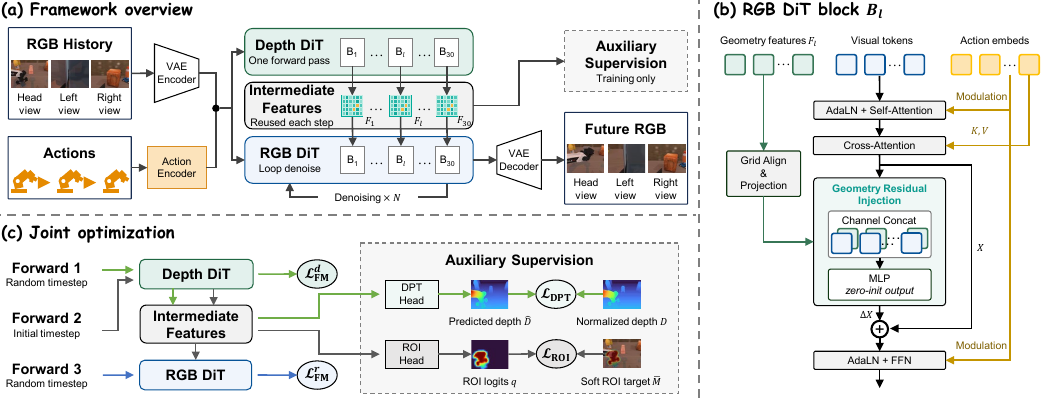}
    \caption{\textbf{Overview of GRIPWorld.}
    (a) Conditioned on RGB history and robot actions, the Depth DiT produces predictive geometry features in one forward pass at the initial noise level ($\sigma=1$).
    These features are reused throughout RGB denoising within each prediction window, without sampling a complete future-depth sequence.
    (b) Action embeddings condition the RGB block through cross-attention and AdaLN modulation.
    Aligned depth features are fused with RGB features through a zero-initialized residual pathway before the FFN.
    (c) Joint optimization uses three forward passes: a random-noise depth pass for depth flow matching and DPT supervision, an initial-noise depth pass for ROI supervision and RGB conditioning, and an RGB pass at an independently sampled noise level for RGB flow matching.
    Both auxiliary heads are used only during training.
    }
    \label{fig:method_overview}
\end{figure}

\subsection{Problem Formulation and Overview}
\label{sec:method_overview}

\noindent\textbf{Problem Formulation.}
We consider action-conditioned visual world prediction for robotic manipulation.
At observation time $t$, the model conditions on RGB history $\mathcal H_t$, the current robot state $s_t$, and prescribed future controls $\mathcal A_t=(a_t,\ldots,a_{t+K-1})$, where $K$ is the prediction horizon.
Each observation $I_j$ may contain RGB images from multiple camera views, and control $a_j$ is applied between observations $I_j$ and $I_{j+1}$.
The goal is to model the visual consequences of these controls as a conditional distribution over future observations:
\begin{equation}
p_{\theta}\!\left(
\mathbf I_{t+1:t+K}
\mid\mathcal H_t,s_t,\mathcal A_t
\right).
\label{eq:method_task}
\end{equation}

\noindent\textbf{Overview.}
As illustrated in~\cref{fig:method_overview}(a), GRIPWorld consists of an action-conditioned depth prediction branch and an RGB generation branch.
The depth branch learns to predict future depth, providing geometry representations for anticipating the effects of robot actions.
Given RGB history and robot controls, it produces predictive features in a single forward pass at the initial noise level.
The RGB branch receives these features through layer-wise residual fusion and reuses them throughout denoising, while retaining its own action conditioning.

To make the geometry representations informative about both future scene structure and local interactions, we introduce two complementary auxiliary objectives.
Auxiliary depth prediction supervises intermediate geometry features at randomly sampled noise levels, while interaction-region prediction directly supervises the initial-noise features supplied to RGB generation.
Both auxiliary heads and their supervision targets are used only during training.
\Cref{sec:geometry_conditioning,sec:joint_supervision} describe the prediction process and the learning objectives, respectively.

\subsection{Single-Pass Geometric Guidance}
\label{sec:geometry_conditioning}

We seek predictive geometric conditions for RGB generation without making a complete future-depth sequence a prerequisite.
To avoid the additional denoising required to sample future depth, we instead condition RGB generation on intermediate depth-branch features produced in a single forward pass at the initial noise level.

This forward pass produces predictive features from RGB history, robot state, prescribed controls, and Gaussian noise at future positions.
The features are directly optimized for RGB prediction and interaction-region prediction during training.
This decouples geometric conditioning from depth sampling, allowing the features to be computed once per prediction window and reused throughout RGB denoising.

\noindent\textbf{Single-pass Feature Extraction.}
Both branches encode the observed RGB history with their respective VAEs and use separate action encoders to obtain temporally aligned embeddings of robot states and controls.
Within each branch, tokens from separately encoded camera views receive learned view embeddings and are processed jointly by DiT self-attention.
In each branch, visual tokens attend to the action embeddings at the corresponding latent time, while Adaptive Layer Normalization (AdaLN) uses action conditioning to modulate the self-attention and feed-forward sublayers. 
Specifically, given the depth branch's RGB-history latents $h$, Gaussian noise $\epsilon_d$ at future positions, and state-and-action embeddings $c$, the depth branch produces predictive features as
\begin{equation}
F=\mathcal D_{\mathrm{feat}}\!\left(
[h;\epsilon_d],c;\sigma=1
\right).
\label{eq:first_step_geometry}
\end{equation}
Here, $\mathcal D_{\mathrm{feat}}$ denotes intermediate feature extraction from the depth DiT, and $F=\{F_\ell\}_{\ell=1}^{L}$ collects the activations from its $L$ blocks.
The history and future latents $[h;\epsilon_d]$ are concatenated along time.
Each depth block passes its intermediate features $F_\ell$ to the corresponding RGB block.

\noindent\textbf{Geometry Feature Fusion.}
A lightweight adapter aligns the depth features with the RGB token grid and feature dimension at each block.
As shown in~\cref{fig:method_overview}(b), the RGB block incorporates these features after action cross-attention and before the feed-forward network (FFN).
The current RGB features $x$ receive a residual computed jointly from $x$ and the aligned depth features $f$:
\begin{equation}
x \leftarrow x+\operatorname{MLP}\!\left(
[\operatorname{LN}(x);\operatorname{LN}(f)]
\right).
\label{eq:geometry_injection}
\end{equation}
Layer Normalization (LN) is applied separately to the two inputs before channel-wise concatenation and a token-wise MLP.
The MLP output projection is zero-initialized, so the added residual is initially zero.
The depth features remain fixed within each prediction window, while the fusion residual is recomputed from the current RGB features at every denoising step.

\noindent\textbf{Autoregressive Rollout.}
Following BWM~\cite{bwm2026bwm}, we construct the visual context from the initial frame and a short history of recent frames.
Within each window, the RGB branch generates the video chunk using depth features computed once and reused throughout denoising.
After generating a chunk, we retain the initial frame and update the recent history with the latest generated RGB frames.
The depth features are recomputed from the updated context and the next action chunk before generating the following window.

\subsection{Learning Interaction-Aware Representations}
\label{sec:joint_supervision}

\noindent\textbf{Generative Learning.}
The depth and RGB branches learn action-conditioned generation of normalized depth and RGB videos, respectively, through flow matching~\cite{lipman2023flow}.
For either branch, a future latent sequence $z$ is mixed with Gaussian noise $\epsilon$ at a sampled noise level $\sigma$:
\begin{equation}
z_\sigma=(1-\sigma)z+\sigma\epsilon.
\label{eq:flow_interpolation}
\end{equation}
Conditioned on RGB history and actions, the branch predicts the target velocity $\epsilon-z$ from $z_\sigma$.
For these generative objectives, noise levels are sampled independently for the two branches, yielding the scheduler-weighted mean-squared velocity losses $\mathcal L_{\mathrm{FM}}^d$ and $\mathcal L_{\mathrm{FM}}^r$.
Both losses are evaluated only at future positions, with the history serving as the observation condition.
The RGB branch is directly supervised only by its flow-matching loss, while the depth branch additionally receives two auxiliary objectives for depth and interaction-region prediction.

\noindent\textbf{Auxiliary Depth Prediction.}
To encourage intermediate features to retain decodable future scene structure, we attach a trainable DPT head initialized from Depth Anything 3~\cite{lin2026depthanything3}.
At randomly sampled noise levels, the DPT head predicts future depth from the depth branch's intermediate features.
The predicted depth $\widehat D$ is supervised by normalized future-depth targets $D$ through an average L1 loss:
\begin{equation}
\mathcal L_{\mathrm{DPT}}
=\operatorname{mean}\!\left|\widehat D-D\right|.
\label{eq:depth_loss}
\end{equation}
This objective provides structural supervision to the shared depth backbone through its random-noise forward pass, whereas interaction-region supervision below acts directly on the initial-noise features used for RGB conditioning.

\begin{figure}[t]
    \centering
    \includegraphics[width=\linewidth]{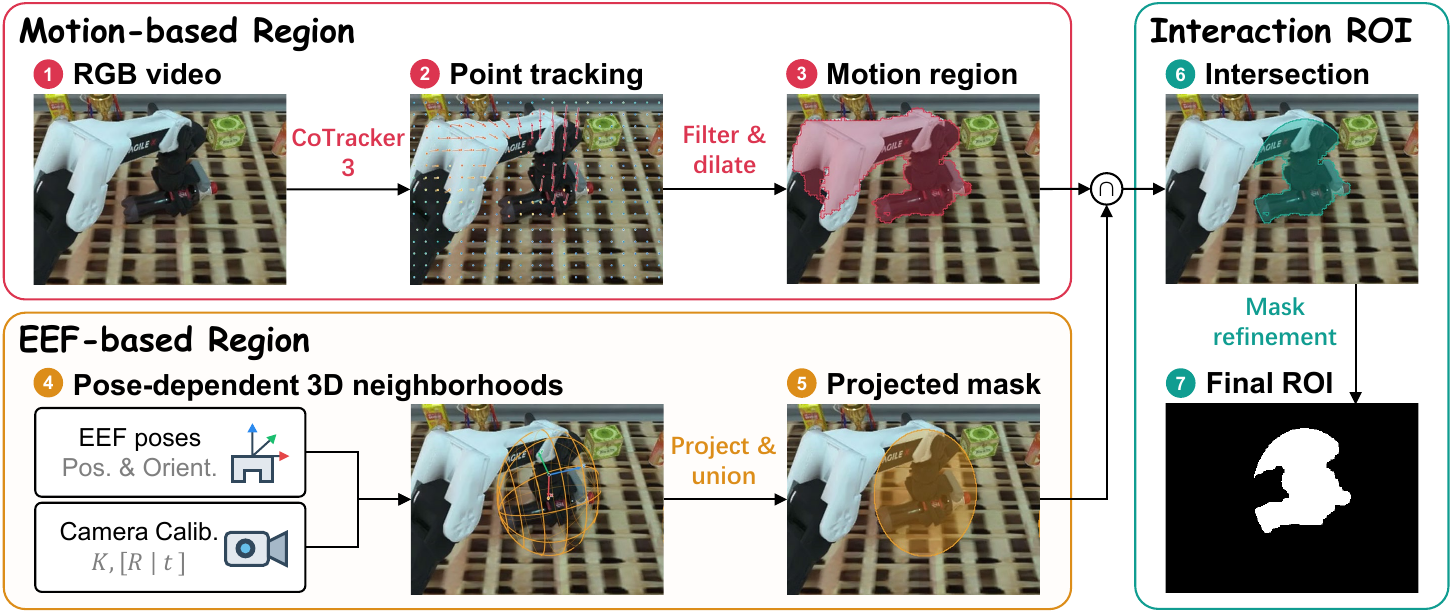}
    \caption{\textbf{Construction of interaction ROI pseudo-labels.}
    Point tracking followed by motion filtering and dilation produces a motion-based region, while projecting pose-dependent 3D EEF neighborhoods and taking their union produces an EEF-based region.
    Their intersection is refined into the final ROI mask, which provides training-only supervision for the initial-noise geometry features used to condition RGB generation.
    }
    \label{fig:roi_construction}
\end{figure}

\noindent\textbf{Interaction ROI Supervision.}
Scene-level geometric supervision does not explicitly prioritize the small regions where robot actions induce manipulation-relevant changes.
To emphasize local interactions, we apply Region-Of-Interest (ROI) supervision to the predictive geometry features $F$ produced by the depth branch at $\sigma=1$ for RGB conditioning.
As illustrated in~\cref{fig:roi_construction}, the motion-based region is obtained by filtering and dilating high-motion points tracked with CoTracker3~\cite{karaev2025cotracker3}.

The end-effector (EEF)-based region is the union of pose-dependent 3D neighborhoods projected into the camera view using its calibration.
Intersecting these two regions and refining the resulting masks yields interaction ROI pseudo-labels $M$.
An ROI head combines features from selected depth blocks to predict token-wise ROI logits $q$.
Temporal union within each latent-frame group and spatial average pooling align the future ROI masks with the depth token grid, yielding soft targets $\bar M$.
The ROI loss is defined as
\begin{equation}
\mathcal L_{\mathrm{ROI}}
=\operatorname{BCEWithLogits}(q,\bar M),
\label{eq:roi_loss}
\end{equation}
and is evaluated only on future head-view tokens of the geometry features supplied to the RGB branch.
It shapes these conditioning features without using the predicted ROI masks to gate fusion or reweight the RGB generation loss.
The objective therefore encourages the geometric conditions themselves to encode localized interaction information alongside scene-level structure.

\noindent\textbf{Joint Optimization.}
We first warm up both branches with their flow-matching objectives at randomly sampled noise levels and the DPT readout, keeping feature fusion and ROI supervision inactive.
Once fusion is enabled, each training batch involves three forward passes followed by a single backward pass on their combined loss, as illustrated in~\cref{fig:method_overview}(c).
The depth branch first processes noisy future depth latents at a randomly sampled noise level $\sigma_d$, yielding the depth flow-matching and DPT losses.
A second forward pass through the same depth backbone uses pure noise at future positions and the fixed initial noise level $\sigma=1$, producing features $F$ for ROI supervision and RGB conditioning.
The RGB branch then processes noisy future RGB latents at a noise level $\sigma_r$ sampled independently of $\sigma_d$, using $F$ as geometry conditioning to compute the RGB flow-matching loss.
With loss weights $\lambda_d$, $\lambda_r$, $\lambda_{\mathrm{DPT}}$, and $\lambda_{\mathrm{ROI}}$, the combined objective is
\begin{equation}
\mathcal L =\lambda_d\mathcal L_{\mathrm{FM}}^d
 +\lambda_r\mathcal L_{\mathrm{FM}}^r 
 +\lambda_{\mathrm{DPT}}\mathcal L_{\mathrm{DPT}}
 +\lambda_{\mathrm{ROI}}\mathcal L_{\mathrm{ROI}}.
\label{eq:joint_objective}
\end{equation}
During backpropagation, the RGB loss flows through the fusion modules and conditioning features $F$ into the same depth backbone, jointly optimizing geometry prediction and RGB generation.
Thus, the initial-noise features are optimized both to identify interaction regions and to support RGB prediction, aligning their training objectives with their role as geometric conditions at inference.

\section{Experiments}
\label{sec:exp}

\begin{figure}[t]
    \centering
    \begingroup
    \normalfont\fontsize{6}{7}\selectfont
    \newlength{\gripreallabelwidth}
    \newlength{\griprealpanelwidth}
    \newlength{\griprealgap}
    \newlength{\griprealgroupgap}
    \newlength{\griprealcasewidth}
    \newlength{\griprealrowhalfheight}
    \newlength{\griprealrowgap}
    \setlength{\gripreallabelwidth}{16pt}
    \setlength{\griprealgap}{1pt}
    \setlength{\griprealgroupgap}{3pt}
    \setlength{\griprealpanelwidth}{\dimexpr(\textwidth-\gripreallabelwidth-9\griprealgap-3\griprealgroupgap)/12\relax}
    \setlength{\griprealcasewidth}{\dimexpr3\griprealpanelwidth+2\griprealgap\relax}
    
    \setlength{\griprealrowhalfheight}{\dimexpr0.375\griprealpanelwidth+1.5pt\relax}
    \setlength{\griprealrowgap}{1.5pt}
    
    \newcommand{\griprealpanel}[1]{
        \raisebox{-0.5\height}[\griprealrowhalfheight][\griprealrowhalfheight]{
            \includegraphics[width=\griprealpanelwidth]{fig/real_robot_comparison/#1}}}
    
    \definecolor{griprealgtbg}{HTML}{F3F4F6}
    \definecolor{griprealoursbg}{HTML}{E8EEF4}
    
    \newcommand{\griprealrowlabel}[1]{
        \raisebox{-0.5\height}[\griprealrowhalfheight][\griprealrowhalfheight]{
            \rotatebox{90}{\shortstack[c]{#1}}}}
    \setlength{\tabcolsep}{0pt}
    \renewcommand{\arraystretch}{1}
    \begin{tabular}{@{}
        w{c}{\gripreallabelwidth}@{\hspace{\griprealgap}}
        *{2}{w{c}{\griprealpanelwidth}@{\hspace{\griprealgap}}}
        w{c}{\griprealpanelwidth}@{\hspace{\griprealgroupgap}}
        *{2}{w{c}{\griprealpanelwidth}@{\hspace{\griprealgap}}}
        w{c}{\griprealpanelwidth}@{\hspace{\griprealgroupgap}}
        *{2}{w{c}{\griprealpanelwidth}@{\hspace{\griprealgap}}}
        w{c}{\griprealpanelwidth}@{\hspace{\griprealgroupgap}}
        *{2}{w{c}{\griprealpanelwidth}@{\hspace{\griprealgap}}}
        w{c}{\griprealpanelwidth}@{}}
        & \multicolumn{3}{>{\centering\arraybackslash}m{\griprealcasewidth}@{\hspace{\griprealgroupgap}}}{Drawer interaction}
        & \multicolumn{3}{>{\centering\arraybackslash}m{\griprealcasewidth}@{\hspace{\griprealgroupgap}}}{Table wiping}
        & \multicolumn{3}{>{\centering\arraybackslash}m{\griprealcasewidth}@{\hspace{\griprealgroupgap}}}{Red block pickup}
        & \multicolumn{3}{>{\centering\arraybackslash}m{\griprealcasewidth}@{}}{Bottle manipulation} \\\noalign{\vskip\griprealrowgap}
        \rowcolor{griprealgtbg}[0pt][\griprealgroupgap]
        \griprealrowlabel{\textbf{GT}}
        & \griprealpanel{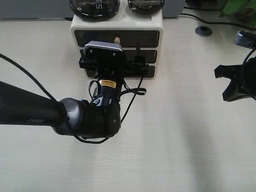}
        & \griprealpanel{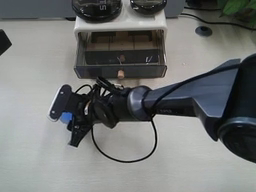}
        & \griprealpanel{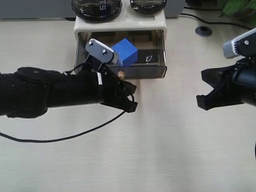}
        & \griprealpanel{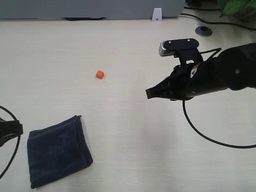}
        & \griprealpanel{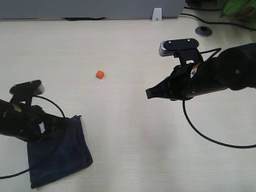}
        & \griprealpanel{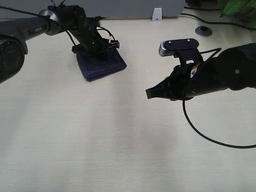}
        & \griprealpanel{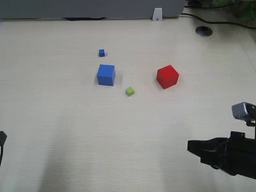}
        & \griprealpanel{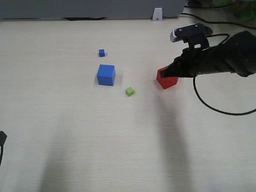}
        & \griprealpanel{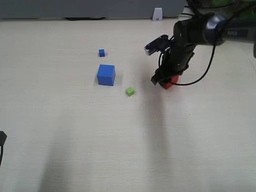}
        & \griprealpanel{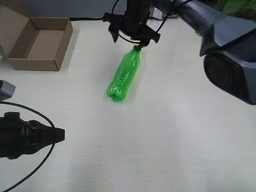}
        & \griprealpanel{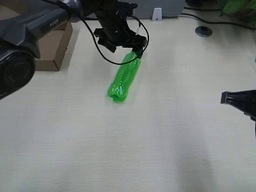}
        & \cellcolor{griprealgtbg}\griprealpanel{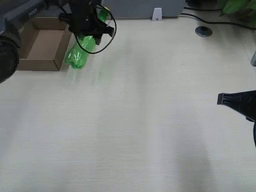} \\\noalign{\vskip\griprealrowgap}
        \griprealrowlabel{BWM}
        & \griprealpanel{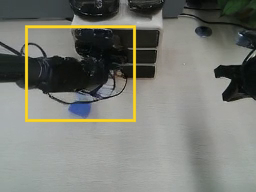}
        & \griprealpanel{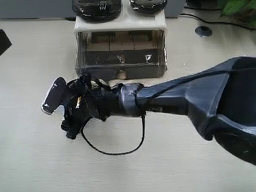}
        & \griprealpanel{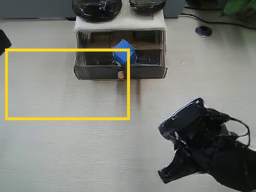}
        & \griprealpanel{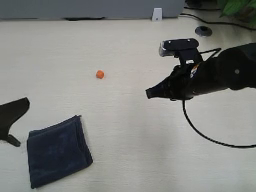}
        & \griprealpanel{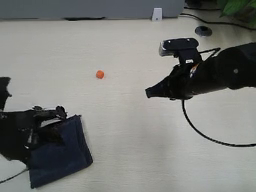}
        & \griprealpanel{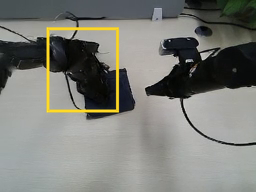}
        & \griprealpanel{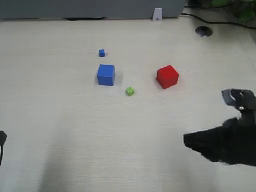}
        & \griprealpanel{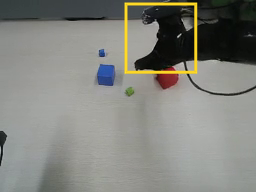}
        & \griprealpanel{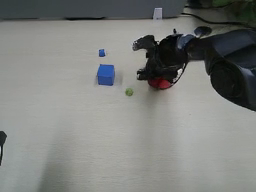}
        & \griprealpanel{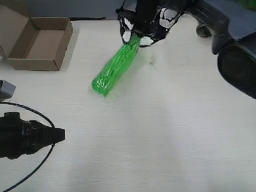}
        & \griprealpanel{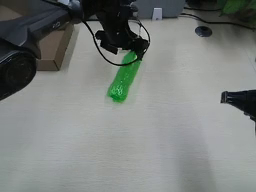}
        & \griprealpanel{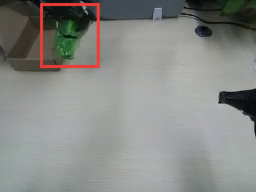} \\\noalign{\vskip\griprealrowgap}
        \griprealrowlabel{Ctrl-\\World}
        & \griprealpanel{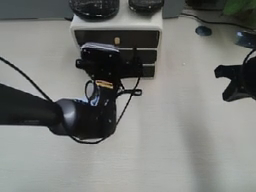}
        & \griprealpanel{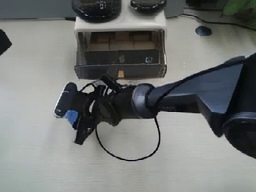}
        & \griprealpanel{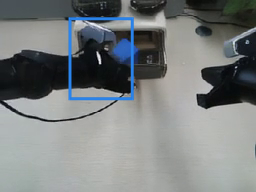}
        & \griprealpanel{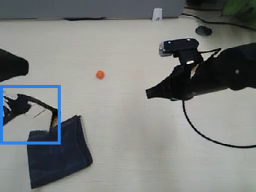}
        & \griprealpanel{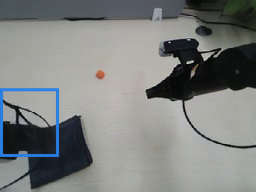}
        & \griprealpanel{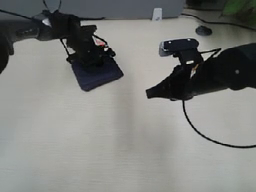}
        & \griprealpanel{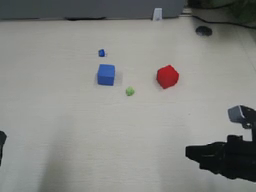}
        & \griprealpanel{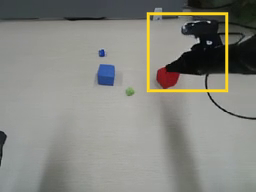}
        & \griprealpanel{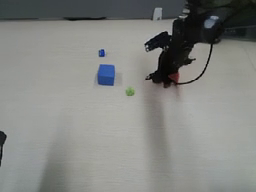}
        & \griprealpanel{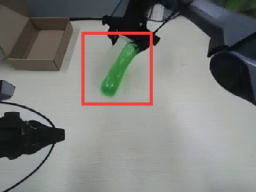}
        & \griprealpanel{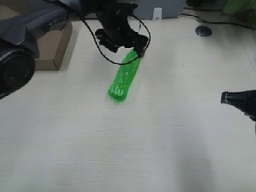}
        & \griprealpanel{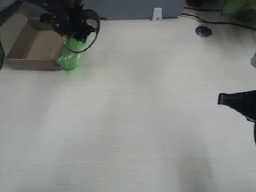} \\\noalign{\vskip\griprealrowgap}
        \griprealrowlabel{IRASim}
        & \griprealpanel{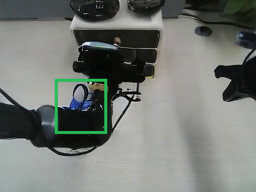}
        & \griprealpanel{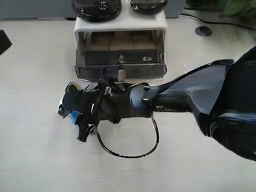}
        & \griprealpanel{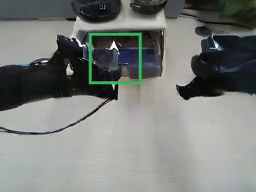}
        & \griprealpanel{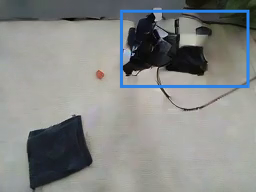}
        & \griprealpanel{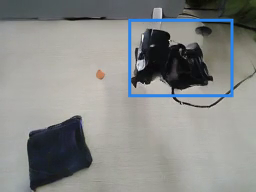}
        & \griprealpanel{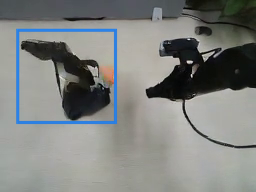}
        & \griprealpanel{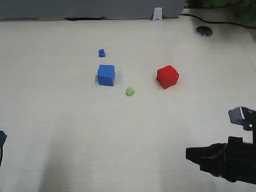}
        & \griprealpanel{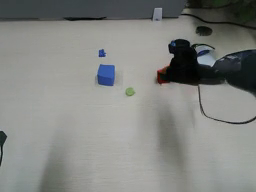}
        & \griprealpanel{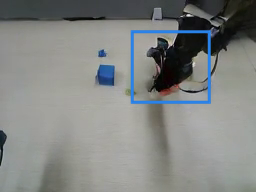}
        & \griprealpanel{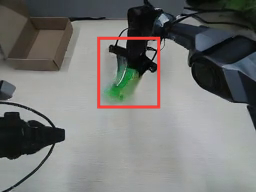}
        & \griprealpanel{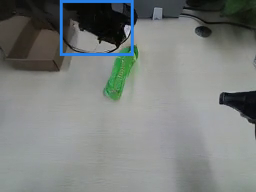}
        & \griprealpanel{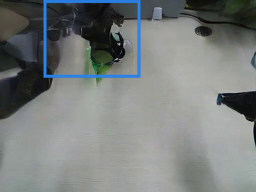} \\\noalign{\vskip\griprealrowgap}
        \griprealrowlabel{Cosmos-\\Predict2.5}
        & \griprealpanel{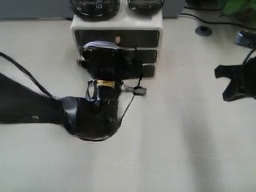}
        & \griprealpanel{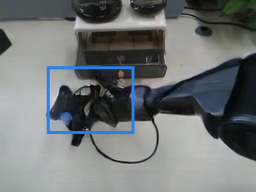}
        & \griprealpanel{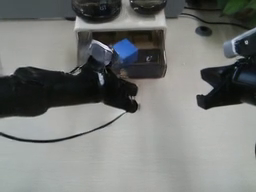}
        & \griprealpanel{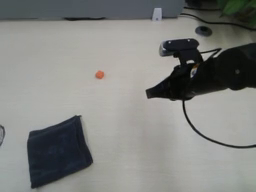}
        & \griprealpanel{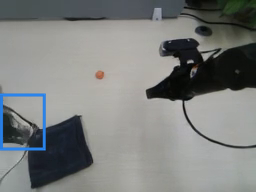}
        & \griprealpanel{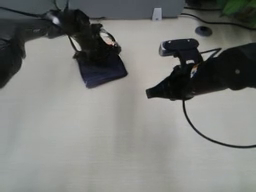}
        & \griprealpanel{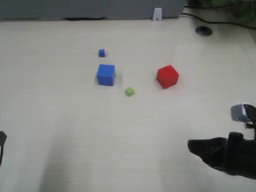}
        & \griprealpanel{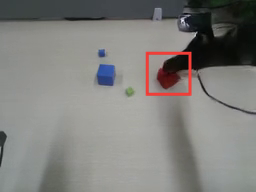}
        & \griprealpanel{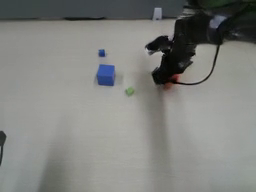}
        & \griprealpanel{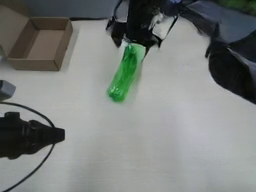}
        & \griprealpanel{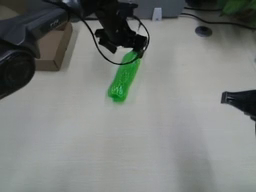}
        & \griprealpanel{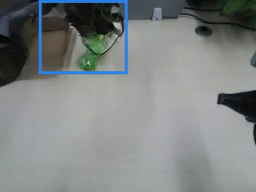} \\\noalign{\vskip\griprealrowgap}
        \rowcolor{griprealoursbg}[0pt][\griprealgroupgap]
        \griprealrowlabel{\textbf{Ours}}
        & \griprealpanel{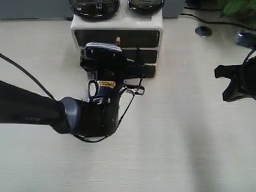}
        & \griprealpanel{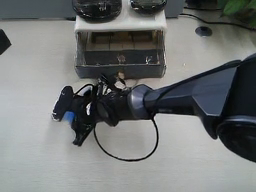}
        & \griprealpanel{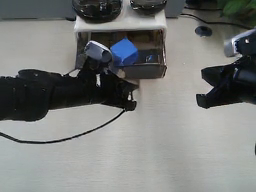}
        & \griprealpanel{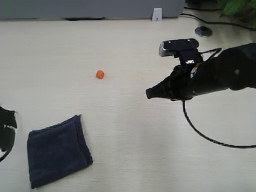}
        & \griprealpanel{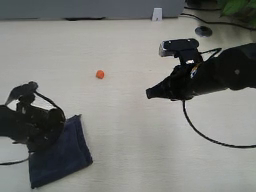}
        & \griprealpanel{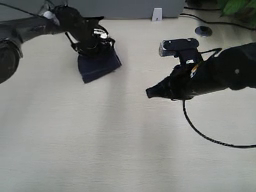}
        & \griprealpanel{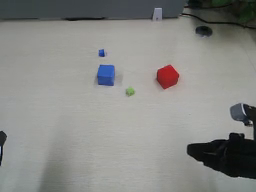}
        & \griprealpanel{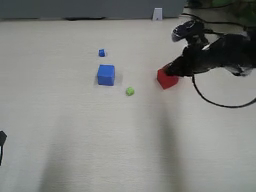}
        & \griprealpanel{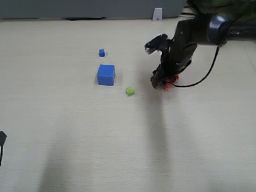}
        & \griprealpanel{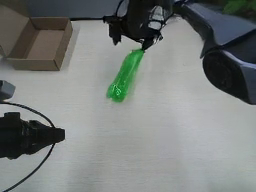}
        & \griprealpanel{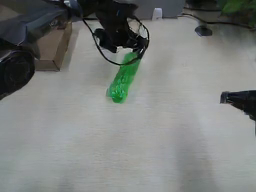}
        & \cellcolor{griprealoursbg}\griprealpanel{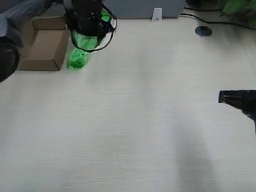} \\
    \end{tabular}
    \par\vspace{3pt}
    {\fontsize{6}{7}\selectfont
    \setlength{\fboxsep}{0pt}
    \setlength{\fboxrule}{0.8pt}
    \textcolor[HTML]{F2CE24}{\fbox{\phantom{\rule{6pt}{4pt}}}}
    ~Action misalignment
    \quad
    \textcolor[HTML]{E83B35}{\fbox{\phantom{\rule{6pt}{4pt}}}}
    ~Object distortion
    \quad
    \textcolor[HTML]{287DE0}{\fbox{\phantom{\rule{6pt}{4pt}}}}
    ~Gripper deformation
    \quad
    \textcolor[HTML]{27B654}{\fbox{\phantom{\rule{6pt}{4pt}}}}
    ~Spatial inconsistency
    \par}
    \endgroup
    \caption{\textbf{Qualitative comparison of video predictions on real-world robot sequences.}
    From left to right, the four examples show drawer interaction, table wiping, red block pickup, and bottle manipulation.
    Each example contains three source-aligned time steps, with reference frames in the top row.
    Colored boxes highlight representative prediction errors, with error types indicated in the legend.
    }
    \label{fig:real_qualitative}
\end{figure}

\subsection{Experimental Setup}
\label{sec:exp_setup}

\noindent\textbf{Implementation Details.}
Our model uses Wan2.2-TI2V-5B as its RGB generation backbone and Wan2.1-T2V-1.3B~\cite{wan2025wan} as its depth backbone. 

Both backbones are adapted using rank-64 LoRA, while the pretrained VAEs remain frozen. 
Both the auxiliary DPT and ROI heads use intermediate features from blocks 6, 12, 18, and 24 of the depth DiT. 
The model jointly predicts 48 future frames for three camera views at $192 \times 256$ resolution, conditioned on a clean initial frame and eight recent history frames with low-level latent noise. 
For the main RoboTwin comparison, we train for 50K optimization steps with an effective batch size of 16 on four RTX PRO 6000 GPUs.

Feature fusion and interaction-region supervision are enabled after a 10K-step warm-up. 
Further implementation details are provided in the supplementary material.

\noindent\textbf{Visual Prediction Evaluation.}
We use the RoboTwin 2.0~\cite{chen2026robotwin} RGB-D demonstrations released by X-WAM~\cite{guo2026xwam}, covering 50 bimanual manipulation tasks under domain-randomized scene configurations. 
The dataset contains 27,500 demonstrations, with 550 per task. 
Each demonstration includes synchronized RGB and depth videos from one head camera and two wrist cameras, with end-effector states and actions. 
We hold out two trajectories per task, yielding 27,400 training and 100 validation trajectories. 
Depth supervision uses the provided depth videos, while head-view ROI labels are generated following~\cref{sec:joint_supervision}. 

Given initial observations and an action sequence, each model generates videos autoregressively using its own predictions as history. 
We report PSNR, SSIM, and LPIPS for visual fidelity. 
For depth agreement, we apply the same frozen Depth Anything V2 Small estimator~\cite{yang2024da2} to generated and reference RGB frames, and compute AbsRel and $\delta_1$ after median scale alignment. 
We additionally evaluate image quality, subject consistency, motion statistics, and trajectory accuracy using metrics adapted from WorldArena~\cite{shang2026worldarena}. 
Global visual and depth metrics are aggregated across camera views, while trajectory accuracy and ROI metrics are evaluated on the head view. 
We also measure full-rollout throughput in frames per second (FPS) to assess inference efficiency.

\noindent\textbf{Real-World Evaluation.}
We use an AgileX Cobot Magic platform with two manipulation arms and grippers, one overhead camera, and two wrist cameras. 
We evaluate video prediction on recorded robot sequences and assess downstream policy utility using $\pi_{0.5}$~\cite{black2025pi05}. 
For policy evaluation, we compare the success rates of a fixed policy checkpoint in each world model and on the physical robot to assess how accurately the models estimate real-world policy performance. 
For policy improvement, we compare policies fine-tuned on real demonstrations alone with those additionally trained on world-model-generated demonstrations to test whether synthetic augmentation improves physical task success under limited real data.

\noindent\textbf{Baselines.}
We compare with IRASim~\cite{zhu2025irasim}, Ctrl-World~\cite{guo2026ctrlworld}, BWM~\cite{bwm2026bwm}, and Cosmos-Predict2.5~\cite{ali2025cosmospredict}.
We reproduce the baselines under comparable training budgets using the same training data.

We also extend IRASim to support joint three-view generation. 
For real-world experiments, all world models are further adapted on the same Cobot Magic demonstrations.

\begin{table}[tbp]
\centering
\caption{
    \textbf{Prediction quality and inference efficiency on RoboTwin 2.0.}
    Panel (a) reports global reconstruction, depth agreement, and inference throughput; panel (b) reports global dynamics and head-view interaction ROI metrics.
    PSNR, SSIM, LPIPS, and image quality (IQ) assess visual quality, while AbsRel and $\delta_1$ assess depth agreement.
    SC denotes subject consistency, and Traj. Acc. denotes trajectory accuracy.
    $\Delta$Flow and $\Delta$Dyn measure absolute deviations in flow magnitude and dynamic degree from reference videos.
    FPS denotes full-rollout inference throughput in frames per second.
    Best and second-best results are shown in bold and underlined, respectively.}
\label{tab:visual_fidelity}
\begingroup\small
\setlength{\tabcolsep}{3.5pt}
\renewcommand{\arraystretch}{1.12}
\par\smallskip\textbf{(a) Global visual quality, depth agreement, and throughput}\par\smallskip
\begin{tabular}{@{}lrrrrrrr@{}}\toprule
Method & PSNR $\uparrow$ & SSIM $\uparrow$ & LPIPS $\downarrow$ & IQ $\uparrow$ & AbsRel $\downarrow$ & $\delta_1$ $\uparrow$ & FPS $\uparrow$ \\ \midrule
IRASim & 17.44 & 0.5033 & 0.4787 & 0.3691 & 1.5003 & 0.3556 & 2.293 \\
Ctrl-World & 20.00 & 0.6313 & 0.3427 & 0.4589 & 1.0221 & 0.4840 & 1.123 \\
BWM & 21.75 & \underline{0.6926} & 0.2452 & 0.5059 & 0.8008 & \underline{0.5799} & \textbf{6.563} \\
Cosmos-Predict2.5 & \underline{21.90} & 0.6773 & \underline{0.2227} & \underline{0.5229} & \underline{0.7717} & 0.5103 & 2.389 \\
\textbf{Ours} & \textbf{24.53} & \textbf{0.7483} & \textbf{0.1589} & \textbf{0.5442} & \textbf{0.5432} & \textbf{0.6310} & \underline{5.695} \\
\bottomrule\end{tabular}
\par\smallskip\textbf{(b) Global dynamics and interaction ROI}\par\smallskip
\begin{tabular}{@{}lrrrrrrrrr@{}}\toprule
Method & SC $\uparrow$ & $\Delta$Flow $\downarrow$ & $\Delta$Dyn $\downarrow$ & Traj. Acc. $\uparrow$ & PSNR $\uparrow$ & SSIM $\uparrow$ & LPIPS $\downarrow$ & AbsRel $\downarrow$ & $\delta_1$ $\uparrow$ \\ \midrule
IRASim & 0.5952 & 0.9896 & 0.1122 & 5.7395 & 12.79 & 0.2632 & 0.5482 & 0.4211 & 0.3539 \\
Ctrl-World & \textbf{0.6149} & 3.2656 & 0.1058 & 9.2471 & 13.19 & 0.3319 & 0.4481 & 0.3717 & 0.4535 \\
BWM & 0.6067 & 0.5852 & 0.0593 & \underline{11.8689} & 13.62 & 0.3668 & 0.3543 & 0.3363 & 0.5587 \\
Cosmos-Predict2.5 & \underline{0.6103} & \underline{0.4540} & \underline{0.0275} & 5.7910 & \underline{16.43} & \underline{0.4862} & \underline{0.2490} & \underline{0.2652} & \underline{0.6001} \\
\textbf{Ours} & 0.6096 & \textbf{0.3313} & \textbf{0.0235} & \textbf{12.4807} & \textbf{19.55} & \textbf{0.5897} & \textbf{0.1443} & \textbf{0.1858} & \textbf{0.7561} \\
\bottomrule\end{tabular}
\endgroup
\end{table}

\subsection{Visual and Spatial Fidelity}
\label{sec:exp_quality}

\noindent\textbf{Overall Simulation Quality.}
As shown in~\cref{tab:visual_fidelity}, our model improves both visual fidelity and depth agreement over the four baselines. 
For visual quality, ours improves PSNR by 2.63~dB and reduces LPIPS by 28.6\% relative to Cosmos-Predict2.5, the strongest baseline on these metrics. 
For depth agreement, ours reduces AbsRel by 29.6\% relative to Cosmos-Predict2.5 and achieves the highest $\delta_1$ of 0.6310, indicating better preservation of scene structure in the generated RGB videos.

Our model also leads in IQ and trajectory accuracy while achieving the lowest $\Delta$Flow and $\Delta$Dyn among the compared methods. 
Our SC score, which measures temporal consistency through full-frame features, is slightly lower than that of Ctrl-World.

\noindent\textbf{Interaction-region Fidelity.}
We separately evaluate interaction regions to assess local prediction fidelity that can be obscured by scene-wide averages. 
Our model outperforms all four baselines on all five ROI metrics, reducing ROI-LPIPS and ROI-AbsRel by 42.0\% and 29.9\% relative to Cosmos-Predict2.5, respectively. 
These results demonstrate improved appearance and spatial fidelity within robot--object interaction regions.

\noindent\textbf{Inference Throughput.}
Despite its dual-branch design, GRIPWorld achieves 5.695 FPS, retaining 86.8\% of the throughput of the fastest baseline, BWM, and outperforming the other three baselines by 2.38--5.07$\times$ in throughput.
Together with the gains in visual and spatial fidelity, these results show that GRIPWorld combines predictive geometric guidance with competitive inference throughput.

\subsection{Real-World Robot Experiments}
\label{sec:exp_real-robot}

We evaluate real-world video prediction and policy utility on five tasks: red block pickup (T1), table wiping (T2), switch pressing (T3), drawer opening (T4), and green bottle manipulation (T5).
These tasks span object grasping, surface contact, articulated-object interaction, and bimanual coordination.
All world models are adapted on the full set of 250 real-world demonstrations.

\begin{figure}[t]
    \centering
    \begingroup
    \normalfont\fontsize{6}{7}\selectfont
    \newlength{\gripmodulelabelwidth}
    \newlength{\gripmodulepanelwidth}
    \newlength{\gripmodulegap}
    \newlength{\gripmodulerowhalfheight}
    \newlength{\gripmodulerowgap}
    \setlength{\gripmodulelabelwidth}{16pt}
    \setlength{\gripmodulegap}{1pt}
    \setlength{\gripmodulepanelwidth}{\dimexpr(\columnwidth-\gripmodulelabelwidth-5\gripmodulegap)/5\relax}
    
    \setlength{\gripmodulerowhalfheight}{\dimexpr0.375\gripmodulepanelwidth+1.5pt\relax}
    \setlength{\gripmodulerowgap}{1.5pt}
    
    \newcommand{\gripmodulepanel}[1]{
        \raisebox{-0.5\height}[\gripmodulerowhalfheight][\gripmodulerowhalfheight]{
            \includegraphics[width=\gripmodulepanelwidth]{fig/module_details/images/#1}}}
    
    \newcommand{\gripmodulerowlabel}[1]{
        \raisebox{-0.5\height}[\gripmodulerowhalfheight][\gripmodulerowhalfheight]{
            \rotatebox{90}{\shortstack[c]{#1}}}}
    \setlength{\tabcolsep}{0pt}
    \renewcommand{\arraystretch}{1}
    \begin{tabular}{@{}
        w{c}{\gripmodulelabelwidth}@{\hspace{\gripmodulegap}}
        *{4}{w{c}{\gripmodulepanelwidth}@{\hspace{\gripmodulegap}}}
        w{c}{\gripmodulepanelwidth}@{}}
        & \shortstack[c]{Predicted\\RGB}
        & \shortstack[c]{Predicted\\depth}
        & \shortstack[c]{Pseudo-GT\\depth}
        & \shortstack[c]{Predicted\\ROI}
        & \shortstack[c]{ROI\\soft mask} \\\noalign{\vskip\gripmodulerowgap}
        \gripmodulerowlabel{Drawer\\interaction}
        & \gripmodulepanel{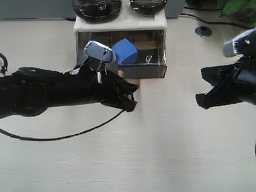}
        & \gripmodulepanel{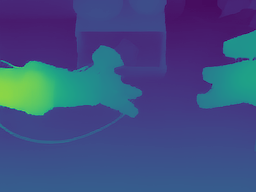}
        & \gripmodulepanel{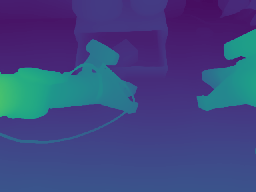}
        & \gripmodulepanel{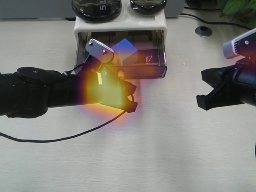}
        & \gripmodulepanel{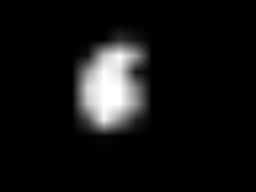} \\\noalign{\vskip\gripmodulerowgap}
        \gripmodulerowlabel{Red block\\pickup}
        & \gripmodulepanel{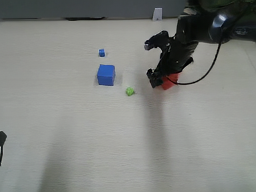}
        & \gripmodulepanel{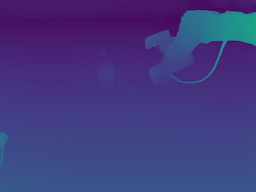}
        & \gripmodulepanel{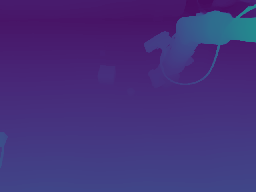}
        & \gripmodulepanel{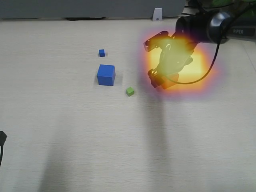}
        & \gripmodulepanel{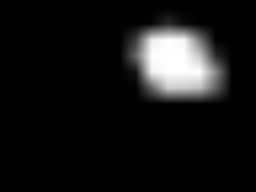} \\\noalign{\vskip\gripmodulerowgap}
        \gripmodulerowlabel{Bottle\\manipulation}
        & \gripmodulepanel{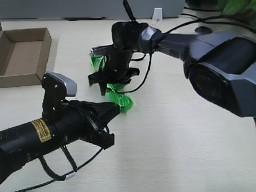}
        & \gripmodulepanel{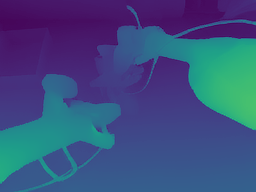}
        & \gripmodulepanel{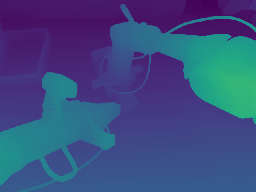}
        & \gripmodulepanel{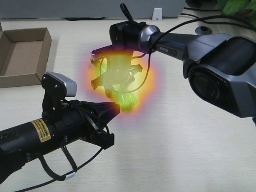}
        & \gripmodulepanel{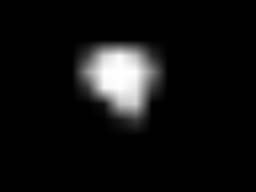} \\
    \end{tabular}
    \endgroup
    \caption{\textbf{Depth and ROI predictions on real-world tasks.}
    Depth is fully sampled from the depth branch for visualization, while ROI predictions are read from the first-step features used for RGB conditioning.
    Depth and ROI targets are pseudo-labels, and ROI predictions are overlaid on reference RGB frames.
    }
    \label{fig:module_details}
\end{figure}

\noindent\textbf{Real-World Video Prediction.}
\Cref{fig:real_qualitative} shows predictions across four tasks, highlighting action-following errors, object and gripper deformation, and spatial inconsistencies in the baselines.
In these examples, GRIPWorld more closely preserves reference gripper poses, object shapes, and gripper--object relations. 
\Cref{fig:module_details} further shows depth samples that capture scene structure.
ROI predictions from the features used for RGB conditioning align with the interaction-region pseudo-labels.

\begin{table}[t]
    \centering
    \caption{
    \textbf{World-model evaluation of a fixed policy across five tasks.}
    Task success rates are reported in percent and MAE in percentage points.
    $r$ and $\rho$ denote Pearson and Spearman correlations across tasks.
    Bold and underlined values indicate the best and second-best results.
    }
    \label{tab:policy_eval}
    \small
    \setlength{\tabcolsep}{4pt}
    \renewcommand{\arraystretch}{1.0}
    
    \begin{tabular}{@{}lcccccccc@{}}
        \toprule
        Evaluator & T1 & T2 & T3 & T4 & T5 & MAE $\downarrow$ & $r$ $\uparrow$ & $\rho$ $\uparrow$ \\
        \midrule
        Physical robot & 85 & 75 & 85 & 80 & 45 & -- & -- & -- \\
        \midrule
        IRASim & 20 & 45 & 40 & 5 & 10 & 50.0 & 0.373 & 0.154 \\
        Ctrl-World & 50 & 55 & 30 & 10 & 15 & 42.0 & 0.414 & 0.154 \\
        BWM & 55 & 90 & 40 & 50 & 20 & 29.0 & \underline{0.499} & \underline{0.205} \\
        Cosmos-Predict2.5 & 60 & 85 & 50 & 50 & 55 & \underline{22.0} & 0.000 & $-0.289$ \\
        \textbf{Ours} & 70 & 90 & 75 & 65 & 50 & \textbf{12.0} & \textbf{0.641} & \textbf{0.359} \\
        \bottomrule
    \end{tabular}
\end{table}

\begin{figure}[t]
    \centering
    \includegraphics[width=.56\linewidth]{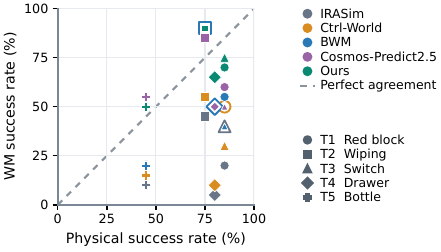}
    \caption{
    \textbf{Predicted versus physical policy success rates.}
    Each point compares simulated and physical success rates for the same policy and task.
    Colors denote world models and shapes denote tasks.
    The dashed line indicates perfect agreement, and concentric markers show overlapping values.
    }
    \label{fig:policy_correlation}
\end{figure}

\begin{table}[t]
    \centering
    \caption{
    \textbf{Policy improvement on the physical robot (\%).}
    Model names identify the source of synthetic demonstrations, and Avg. denotes the mean across five tasks.
    Bold and underlined values indicate the best and second-best results.
    }
    \label{tab:data_engine}
    \small
    \setlength{\tabcolsep}{4pt}
    \renewcommand{\arraystretch}{1.0}
    
    \begin{tabular}{@{}lcccccc@{}}
        \toprule
        Fine-tuning data & T1 & T2 & T3 & T4 & T5 & Avg. $\uparrow$ \\
        \midrule
        50\% real & 45 & 65 & 65 & 55 & 35 & 53.0 \\
        \midrule
        50\% real + 50\% IRASim & 25 & 30 & 55 & 10 & 10 & 26.0 \\
        50\% real + 50\% Ctrl-World & 70 & 55 & \underline{70} & 20 & 30 & 49.0 \\
        50\% real + 50\% BWM & 50 & 65 & \underline{70} & 50 & 40 & 55.0 \\
        50\% real + 50\% Cosmos-Predict2.5 & 75 & 20 & 55 & 40 & 40 & 46.0 \\
        50\% real + 50\% \textbf{Ours} & \underline{80} & \underline{70} & \underline{70} & \underline{60} & \textbf{50} & \underline{66.0} \\
        \midrule
        100\% real & \textbf{85} & \textbf{75} & \textbf{85} & \textbf{80} & \underline{45} & \textbf{74.0} \\
        \bottomrule
    \end{tabular}
\end{table}

\noindent\textbf{Policy Evaluation.}
We compare task success rates from 20 closed-loop trials per task in each world model with 20 physical trials per task of the same fixed $\pi_{0.5}$ checkpoint.
As shown in~\cref{tab:policy_eval}, GRIPWorld achieves the lowest MAE at 12 percentage points, reducing the error of the next-best model by 45.5\%.
It also obtains the highest Pearson ($r=0.641$) and Spearman ($\rho=0.359$) correlations, with every task's absolute error within 15 percentage points, as visualized in~\cref{fig:policy_correlation}.
These results support more accurate estimation of this policy's physical success rates, although agreement in task-level ordering remains limited.

\noindent\textbf{Policy Improvement.}
We compare policy fine-tuning on 50\% real demonstrations, a 50\% real and 50\% synthetic mixture, and 100\% real demonstrations.
The mixture retains the same fixed real subset and replaces the other half with corresponding world-model-generated demonstrations. 
All policies use the same starting checkpoint and optimization schedule and are evaluated in 20 physical trials per task.
As shown in~\cref{tab:data_engine}, GRIPWorld augmentation increases average success from 53\% to 66\%, improving all five tasks over the 50\% real-data baseline.
It exceeds BWM, the strongest other synthetic-data baseline on average, by 11 percentage points and comes within 8 points of the 100\% real-data reference.
Stronger video metrics or more accurate policy evaluation do not uniformly translate into better augmentation outcomes, and several baselines reduce success relative to using the real subset alone.
GRIPWorld improves both policy evaluation accuracy and downstream policy learning, demonstrating the utility of its generated observations across these two uses.

\subsection{Ablation Studies}
\label{sec:exp_ablation}

\begin{figure}[!htbp]
    \centering
    \begingroup
    \normalfont\fontsize{6}{7}\selectfont
    \newlength{\gripabllabelwidth}
    \newlength{\gripablpanelwidth}
    \newlength{\gripablgap}
    \newlength{\gripablgroupgap}
    \newlength{\gripablcasewidth}
    \newlength{\gripablrowhalfheight}
    \newlength{\gripablrowgap}
    \setlength{\gripabllabelwidth}{16pt}
    \setlength{\gripablgap}{1pt}
    \setlength{\gripablgroupgap}{3pt}
    \setlength{\gripablpanelwidth}{\dimexpr(\columnwidth-\gripabllabelwidth-5\gripablgap-\gripablgroupgap)/6\relax}
    \setlength{\gripablcasewidth}{\dimexpr3\gripablpanelwidth+2\gripablgap\relax}
    
    \setlength{\gripablrowhalfheight}{\dimexpr0.375\gripablpanelwidth+1.5pt\relax}
    \setlength{\gripablrowgap}{1.5pt}
    
    \newcommand{\gripablpanel}[1]{
        \raisebox{-0.5\height}[\gripablrowhalfheight][\gripablrowhalfheight]{
            \includegraphics[width=\gripablpanelwidth]{fig/ablation_comparison/#1}}}
    
    \definecolor{gripablgtbg}{HTML}{F3F4F6}
    \definecolor{gripablfullbg}{HTML}{E8EEF4}
    
    \newcommand{\gripablrowlabel}[1]{
        \raisebox{-0.5\height}[\gripablrowhalfheight][\gripablrowhalfheight]{
            \rotatebox{90}{\shortstack[c]{#1}}}}
    \setlength{\tabcolsep}{0pt}
    \renewcommand{\arraystretch}{1}
    \begin{tabular}{@{}
        w{c}{\gripabllabelwidth}@{\hspace{\gripablgap}}
        *{2}{w{c}{\gripablpanelwidth}@{\hspace{\gripablgap}}}
        w{c}{\gripablpanelwidth}@{\hspace{\gripablgroupgap}}
        *{2}{w{c}{\gripablpanelwidth}@{\hspace{\gripablgap}}}
        w{c}{\gripablpanelwidth}@{}}
        & \multicolumn{3}{>{\centering\arraybackslash}m{\gripablcasewidth}@{\hspace{\gripablgroupgap}}}{Block stacking}
        & \multicolumn{3}{>{\centering\arraybackslash}m{\gripablcasewidth}@{}}{Bowl stacking} \\\noalign{\vskip\gripablrowgap}
        \rowcolor{gripablgtbg}[0pt][\gripablgroupgap]
        \gripablrowlabel{\textbf{GT}}
        & \gripablpanel{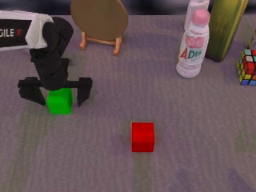}
        & \gripablpanel{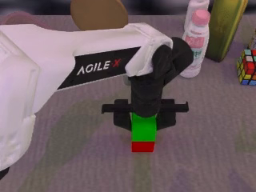}
        & \gripablpanel{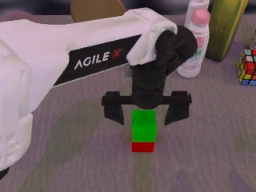}
        & \gripablpanel{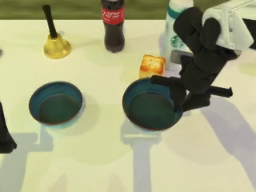}
        & \gripablpanel{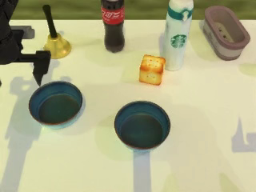}
        & \gripablpanel{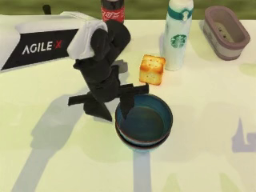} \\\noalign{\vskip\gripablrowgap}
        \gripablrowlabel{RGB\\only}
        & \gripablpanel{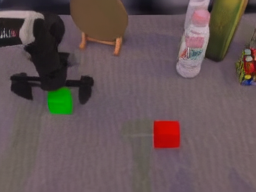}
        & \gripablpanel{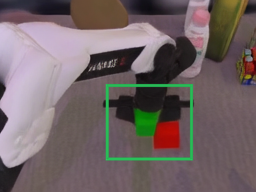}
        & \gripablpanel{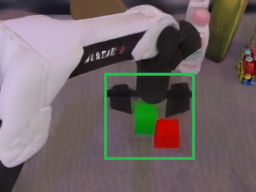}
        & \gripablpanel{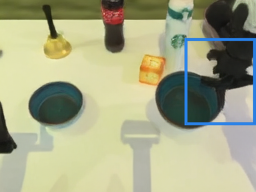}
        & \gripablpanel{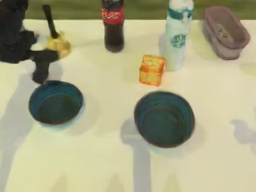}
        & \gripablpanel{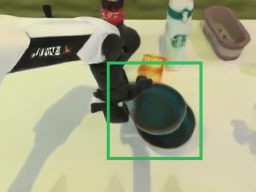} \\\noalign{\vskip\gripablrowgap}
        \gripablrowlabel{RGB +\\Depth}
        & \gripablpanel{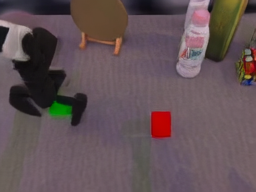}
        & \gripablpanel{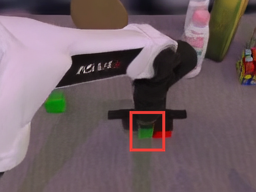}
        & \gripablpanel{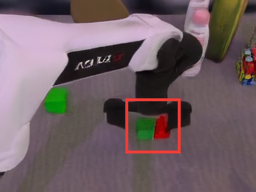}
        & \gripablpanel{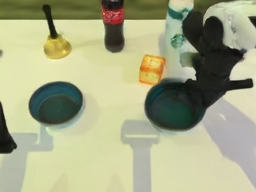}
        & \gripablpanel{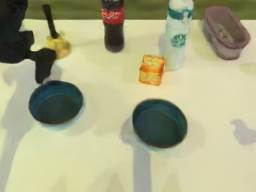}
        & \gripablpanel{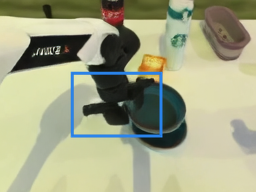} \\\noalign{\vskip\gripablrowgap}
        \gripablrowlabel{w/o\\$\mathcal L_{\mathrm{ROI}}$}
        & \gripablpanel{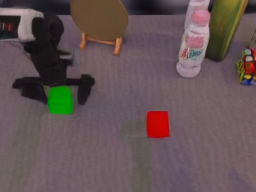}
        & \gripablpanel{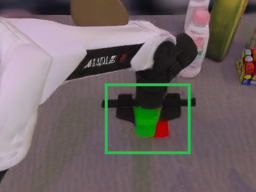}
        & \gripablpanel{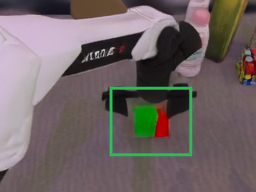}
        & \gripablpanel{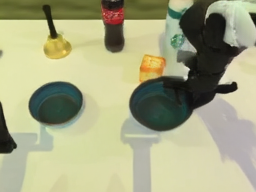}
        & \gripablpanel{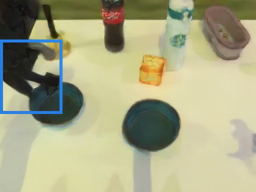}
        & \gripablpanel{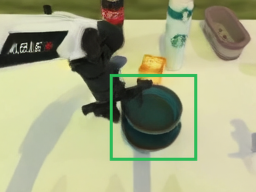} \\\noalign{\vskip\gripablrowgap}
        \gripablrowlabel{w/o\\$\mathcal L_{\mathrm{DPT}}$}
        & \gripablpanel{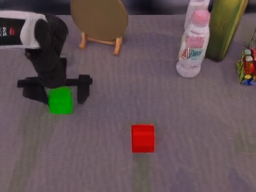}
        & \gripablpanel{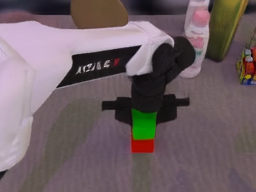}
        & \gripablpanel{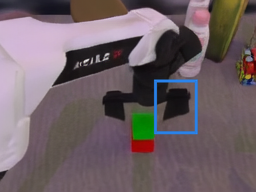}
        & \gripablpanel{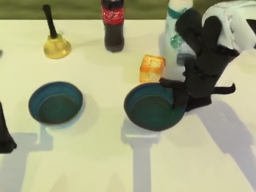}
        & \gripablpanel{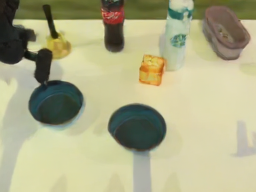}
        & \gripablpanel{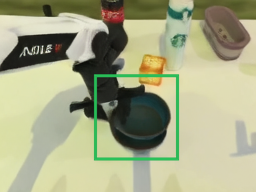} \\\noalign{\vskip\gripablrowgap}
        \rowcolor{gripablfullbg}[0pt][\gripablgroupgap]
        \gripablrowlabel{\textbf{Full}}
        & \gripablpanel{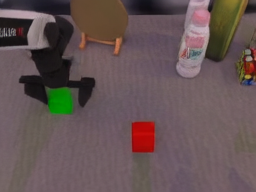}
        & \gripablpanel{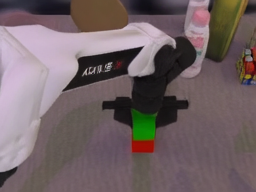}
        & \gripablpanel{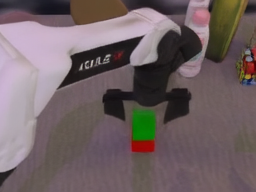}
        & \gripablpanel{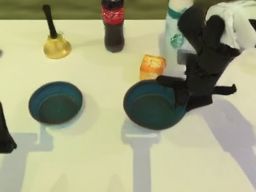}
        & \gripablpanel{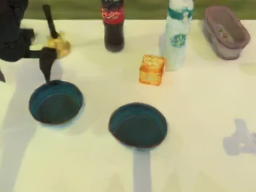}
        & \gripablpanel{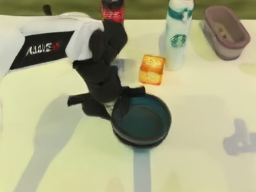} \\
    \end{tabular}
    \par\vspace{3pt}
    
    {\fontsize{6}{7}\selectfont
    \setlength{\fboxsep}{0pt}
    \setlength{\fboxrule}{0.8pt}
    \begin{tabular}{@{}l@{\hspace{8pt}}l@{\hspace{8pt}}l@{}}
        \textcolor[HTML]{E83B35}{\fbox{\phantom{\rule{6pt}{4pt}}}}~Object distortion
        & \textcolor[HTML]{287DE0}{\fbox{\phantom{\rule{6pt}{4pt}}}}~Gripper deformation
        & \textcolor[HTML]{27B654}{\fbox{\phantom{\rule{6pt}{4pt}}}}~Spatial inconsistency
    \end{tabular}
    \par}
    \endgroup
    \caption{\textbf{Qualitative ablations on RoboTwin 2.0.}
    Left and right groups show block stacking and bowl stacking.
    Colored boxes mark prediction errors categorized in the legend.
    }
    \label{fig:ablation_qualitative}
\end{figure}

\noindent\textbf{Effect of Depth Branch.}
All variants in~\cref{tab:ablation} are trained for 30K steps with an effective batch size of 8.
RGB + Depth adds a depth prediction branch and feature injection to RGB-only, training both branches with flow matching alone.

Global AbsRel decreases from 0.7799 to 0.7383, and all five ROI metrics improve, showing the benefits of depth features even without auxiliary supervision.
With single-pass depth guidance, the full model retains 91.3\% of RGB-only throughput, corresponding to a 9.6\% increase in rollout time under matched inference settings.

\begin{table}[!htbp]
\centering
\caption{
    \textbf{Component ablations on RoboTwin 2.0.}
    Depth branch includes depth prediction and RGB feature injection, while DPT and ROI denote auxiliary losses.
    Global visual and depth metrics aggregate three views, while trajectory accuracy and ROI metrics use the head view.
    FPS measures full-rollout throughput.
    Bold and underlined values indicate the best and second-best results.}
\label{tab:ablation}
\begingroup\small
\setlength{\tabcolsep}{3.5pt}
\renewcommand{\arraystretch}{1.12}
\par\smallskip\textbf{(a) Components and global visual/depth quality}\par\smallskip
\begin{tabular}{@{}lrrrrrrrrr@{}}\toprule
Variant & Depth & DPT & ROI & PSNR $\uparrow$ & SSIM $\uparrow$ & LPIPS $\downarrow$ & IQ $\uparrow$ & AbsRel $\downarrow$ & $\delta_1$ $\uparrow$ \\ \midrule
RGB-only & -- & -- & -- & 21.54 & 0.6763 & 0.2394 & 0.5300 & 0.7799 & 0.5560 \\
RGB + Depth & $\checkmark$ & -- & -- & 21.68 & 0.6825 & 0.2368 & 0.5374 & 0.7383 & 0.5688 \\
w/o $\mathcal L_{\mathrm{ROI}}$ & $\checkmark$ & $\checkmark$ & -- & 22.12 & 0.6958 & 0.2172 & 0.5342 & \underline{0.6575} & \underline{0.5837} \\
w/o $\mathcal L_{\mathrm{DPT}}$ & $\checkmark$ & -- & $\checkmark$ & \underline{22.79} & \underline{0.7016} & \underline{0.2094} & \underline{0.5377} & 0.6719 & 0.5805 \\
\textbf{Full} & $\checkmark$ & $\checkmark$ & $\checkmark$ & \textbf{22.86} & \textbf{0.7095} & \textbf{0.2081} & \textbf{0.5411} & \textbf{0.6521} & \textbf{0.5932} \\
\bottomrule\end{tabular}
\par\smallskip\textbf{(b) Global dynamics, interaction ROI, and throughput}\par\smallskip
\begin{tabular}{@{}lrrrrrrrrrr@{}}\toprule
Variant & SC $\uparrow$ & $\Delta$Flow $\downarrow$ & $\Delta$Dyn $\downarrow$ & Traj. Acc. $\uparrow$ & PSNR $\uparrow$ & SSIM $\uparrow$ & LPIPS $\downarrow$ & AbsRel $\downarrow$ & $\delta_1$ $\uparrow$ & FPS $\uparrow$ \\ \midrule
RGB-only & 0.5832 & 0.5194 & 0.0464 & 8.7452 & 14.58 & 0.3777 & 0.3214 & 0.3001 & 0.5388 & \textbf{6.252} \\
RGB + Depth & \underline{0.5993} & 0.5024 & 0.0441 & 9.1795 & 14.64 & 0.3842 & 0.2991 & 0.2824 & 0.5822 & \underline{5.707} \\
w/o $\mathcal L_{\mathrm{ROI}}$ & 0.5941 & 0.5027 & 0.0459 & 9.0387 & 15.30 & 0.4073 & 0.2759 & 0.2615 & 0.5923 & 5.687 \\
w/o $\mathcal L_{\mathrm{DPT}}$ & 0.5981 & \underline{0.4446} & \underline{0.0394} & \underline{10.9340} & \underline{17.33} & \underline{0.4966} & \underline{0.2013} & \underline{0.2204} & \underline{0.6916} & 5.653 \\
\textbf{Full} & \textbf{0.6060} & \textbf{0.4378} & \textbf{0.0382} & \textbf{11.0928} & \textbf{17.56} & \textbf{0.5001} & \textbf{0.2001} & \textbf{0.2181} & \textbf{0.7013} & \underline{5.707} \\
\bottomrule\end{tabular}
\endgroup
\end{table}

\noindent\textbf{Effect of Auxiliary Supervision.}
Adding $\mathcal{L}_{\mathrm{ROI}}$ to the DPT-supervised variant reduces ROI-LPIPS from 0.2759 to 0.2001 and increases trajectory accuracy from 9.0387 to 11.0928.
Adding $\mathcal{L}_{\mathrm{DPT}}$ to the ROI-supervised variant reduces global AbsRel from 0.6719 to 0.6521.
Full achieves the best results across all quality metrics, supporting the complementary roles of the two objectives.
The four depth-enabled variants have similar throughput, consistent with both auxiliary heads being omitted during RGB inference.
\Cref{fig:ablation_qualitative} provides qualitative comparisons on block stacking and bowl stacking.

\FloatBarrier
\section{Conclusion}
\label{sec:concl}

We presented GRIPWorld, an action-conditioned robot world model with single-pass geometric guidance and interaction-region supervision.
A depth-prediction branch provides spatial features in one forward pass to guide RGB denoising without fully sampling future depth, while interaction-region supervision strengthens their local interaction content.
Experiments demonstrate improved visual fidelity, spatial consistency, and interaction-region prediction.
Real-world results further support its utility for policy evaluation and improvement through synthetic data augmentation.

\FloatBarrier
{\small\setlength{\parskip}{0pt}\setlength{\bibsep}{0pt plus .3pt}
\bibliographystyle{ieeenat_fullname}\bibliography{main}}
\clearpage

\appendix
\newgeometry{left=2.2cm,right=2.2cm,top=3cm,bottom=2cm,headheight=44pt,headsep=20pt}
\linespread{1.0}\selectfont
\setlength{\parskip}{2pt plus .5pt}
\setlength{\textfloatsep}{9pt plus 2pt}
\setlength{\floatsep}{8pt plus 2pt}
\setlength{\intextsep}{8pt plus 2pt}
\setcounter{figure}{0}\setcounter{table}{0}\setcounter{equation}{0}\setcounter{algorithm}{0}
\renewcommand{\thefigure}{S\arabic{figure}}
\renewcommand{\thetable}{S\arabic{table}}
\renewcommand{\theequation}{S\arabic{equation}}
\renewcommand{\thealgorithm}{S\arabic{algorithm}}
\renewcommand{\theHfigure}{supp.\arabic{figure}}
\renewcommand{\theHtable}{supp.\arabic{table}}
\renewcommand{\theHequation}{supp.\arabic{equation}}
{\titlefont Supplementary Material\par}\medskip

In this supplement, we provide additional details on the implementation of GRIPWorld (\cref{sec:supp_implementation}) and the construction of interaction ROI labels (\cref{sec:supp_roi}).
We also describe baseline adaptation, evaluation protocols, and metrics for the RoboTwin and real-robot experiments (\cref{sec:supp_video_protocol} and~\cref{sec:supp_real_protocols}).
Additional qualitative video comparisons are available on the \href{https://GenerativeIntelligence-HITSZ.github.io/GRIPWorld/}{project page}.

\section{Implementation Details}
\label{sec:supp_implementation}

\subsection{Model Architecture}
The depth branch uses Wan2.1-T2V-1.3B, and the RGB branch uses Wan2.2-TI2V-5B~\cite{wan2025wan}.
Both DiTs have 30 blocks, with hidden widths of 1,536 for depth and 3,072 for RGB.
In each branch, a frozen VAE encodes each camera stream separately.
The DiT adds a learned camera embedding to the tokens from each view and applies self-attention to the combined sequence, so tokens can attend across views.
Each branch has its own action encoder, which groups robot states and controls to match the causal VAE.
The encoder repeats the initial input vector four times for the first latent step and concatenates four consecutive input vectors for each later step.
Two separate two-layer GELU MLPs map each group to the DiT's hidden dimension.
Both output layers are initialized to zero.
One output serves as the cross-attention context for visual tokens at the same latent step.
The other is added to the diffusion timestep embedding for AdaLN in the self-attention and feed-forward layers.

At $192\times256$ pixels, each view has a $12\times16$ depth token grid and a $6\times8$ RGB token grid per latent time step.
At each block, the adapter concatenates each non-overlapping $2\times2$ group of depth tokens along the channel dimension to match the RGB grid within each view and time step.
The adapter normalizes the concatenated features and uses a two-layer SiLU MLP to project them to 3,072 dimensions, matching the hidden size of the RGB tokens.
We normalize the RGB and aligned depth features separately and concatenate them. A second MLP with hidden width 256 maps the result to a residual for each RGB token.
Its output layer is initialized to zero.
The RGB block adds this residual after action cross-attention and before the feed-forward network, at both history and future positions.

Both auxiliary heads read features from blocks 6, 12, 18, and 24 of the depth DiT.
The DPT head reads the pass at a randomly sampled noise level.
It projects each feature level separately and uses a trainable decoder initialized from Depth Anything 3~\cite{lin2026depthanything3} to predict one normalized depth frame per future latent time step for each view.
The ROI head reads the initial-noise pass that supplies features to the RGB branch.
For each future token in the head-camera view, it normalizes and projects the four feature levels to 256 channels each, concatenates them, and predicts one ROI logit with a SiLU MLP of hidden width 256.

\subsection{Training and Rollout Algorithms}
We use $d$ and $r$ for the depth and RGB branches, $\mathcal D$ and $\mathcal R$ for their DiTs, and $c$ for the embeddings of aligned robot states and controls.
Each branch uses its own frozen VAE and action encoder.
To form the RGB-history latents $h$ for depth and $h_r$ for RGB, we keep the first history latent clean and add noise to the remaining history latents at the level listed in~\cref{tab:supp_train}.

\paragraph{Joint Training.}
\Cref{alg:supp_train} shows how we compute the joint loss.
Before fusion starts, we train both branches with flow matching and supervise the depth features with DPT.
Once fusion starts, a second depth pass at $\sigma=1$ provides features for ROI supervision and RGB conditioning.

\begin{algorithm}[t]
\caption{Joint training of GRIPWorld}
\label{alg:supp_train}
\small
\begin{algorithmic}[1]
\Require Depth and RGB clips, action embeddings $c$, targets $D,\bar M$, and the number $k$ of completed optimizer updates
\State Prepare RGB history latents $h,h_r$
\State Encode the full depth and RGB clips and take their future latents $z_d,z_r$
\For{$b\in\{d,r\}$}
    \State Sample a noise level $\sigma_b$ and Gaussian noise $\epsilon_b$
    \State $z_{b,\sigma_b}\gets(1-\sigma_b)z_b+\sigma_b\epsilon_b$
\EndFor
\State $(v_d,G)\gets\mathcal D([h;z_{d,\sigma_d}],c;\sigma_d)$
\State $\mathcal L_{\mathrm{DPT}}\gets\operatorname{MAE}(\operatorname{DPT}(G),D)$
\State $F\gets\varnothing,\quad \mathcal L_{\mathrm{ROI}}\gets 0$
\If{$k\geq k_{\mathrm{fuse}}$}
    \State $F\gets\mathcal D_{\mathrm{feat}}([h;\epsilon_d],c;1)$
    \State $\mathcal L_{\mathrm{ROI}}\gets\operatorname{BCEWithLogits}(\operatorname{ROI}(F),\bar M)$
\EndIf
\State $v_r\gets\mathcal R([h_r;z_{r,\sigma_r}],c;\sigma_r,F)$
\State Compute $\mathcal L_{\mathrm{FM}}^d,\mathcal L_{\mathrm{FM}}^r$ on future positions
\State $\begin{aligned}[t]
    \mathcal L\gets {}&\lambda_d\mathcal L_{\mathrm{FM}}^d+\lambda_r\mathcal L_{\mathrm{FM}}^r\\
    &+\lambda_{\mathrm{DPT}}(\sigma_d)\mathcal L_{\mathrm{DPT}}
    +\lambda_{\mathrm{ROI}}\mathcal L_{\mathrm{ROI}}
\end{aligned}$
\State Backpropagate $\mathcal L$
\end{algorithmic}
\end{algorithm}

We sample the two branches' noise levels independently. Each flow-matching loss is the scheduler-weighted MSE between the predicted velocity $v_b$ and $\epsilon_b-z_b$ over future positions.
DPT reads intermediate depth features $G$. Its targets $D$ are the normalized depth maps at the last frame of each four-frame future group.

The DPT coefficient $\lambda_{\mathrm{DPT}}$ in~\cref{eq:joint_objective} depends on $\sigma_d$ as specified in~\cref{tab:supp_train}.
The feature-only pass $\mathcal D_{\mathrm{feat}}$ reuses the same depth history and future noise $\epsilon_d$ at $\sigma=1$. Its features $F$ feed the ROI head and the RGB DiT.
The ROI loss uses only the future head-camera tokens, with soft targets $\bar M$ from \cref{sec:supp_roi}.
Once fusion starts at $k_{\mathrm{fuse}}$, the RGB loss also backpropagates through $F$ into the depth DiT.

\paragraph{Autoregressive Rollout.}
At inference, \cref{alg:supp_rollout} generates one RGB window at a time from the fixed initial frame, recent RGB frames, and the controls for that window.
When too few recent frames are available, we fill the missing history slots with copies of the initial frame.
If the final window is short, we repeat the last control to fill it and discard the generated frames corresponding to the padding.

The depth DiT computes $F$ once per window.
The RGB DiT reuses $F$ at every denoising step and recomputes the fusion residuals from the current RGB tokens.
After each step, we restore the history prefix to the conditioning latents $h_r$.
Before decoding, we replace that prefix with the clean history latents $h_r^0$.

\begin{algorithm}[t]
\caption{Autoregressive RGB rollout}
\label{alg:supp_rollout}
\small
\begin{algorithmic}[1]
\Require Fixed initial RGB frame, available RGB history, per-window action embeddings $c_w$, and RGB denoising schedule
\Ensure Generated RGB sequence $\widehat{\mathbf I}$
\State $\widehat{\mathbf I}\gets[\,]$
\For{each prediction window $w$}
    \State Encode the fixed initial frame and recent RGB history
    \State Save the clean RGB history latents $h_r^0$ and prepare $h,h_r$
    \State Sample independent future Gaussian noise $\epsilon_d,\epsilon_r$
    \State $F\gets\mathcal D_{\mathrm{feat}}([h;\epsilon_d],c_w;1)$
    \State $Z\gets[h_r;\epsilon_r]$
    \For{each RGB denoising level $\sigma$}
        \State $v_r\gets\mathcal R(Z,c_w;\sigma,F)$
        \State $Z\gets\operatorname{SchedulerStep}(Z,v_r,\sigma)$
        \State Restore the history prefix of $Z$ to $h_r$
    \EndFor
    \State Restore the history prefix of $Z$ to $h_r^0$
    \State Decode $Z$ with the RGB VAE
    \State Append the valid future frames to $\widehat{\mathbf I}$
    \State Use the newest RGB frames as recent history
\EndFor
\State \Return $\widehat{\mathbf I}$
\end{algorithmic}
\end{algorithm}

\subsection{Training Configuration}
\label{sec:supp_training_config}
\Cref{tab:supp_train} gives the settings for RoboTwin training and real-robot adaptation. The loss weights apply to the enabled objectives in each variant.
LoRA adapts the query, key, value, and output projections in attention, both linear layers in each FFN, the time projection, and the prediction head.
The optimizer applies an update after gradient accumulation when needed. We clip the depth-side and RGB-side gradient norms separately.
During real-robot adaptation, we simulate a cold start in 20\% of training windows by filling all history slots with the last observed frame.

\begin{table}[tbp]
\centering
\small
\caption{\textbf{GRIPWorld training configurations.} Spatial size is height by width per camera view.}
\label{tab:supp_train}
\setlength{\tabcolsep}{3pt}
\begin{tabularx}{\linewidth}{@{}>{\raggedright\arraybackslash}p{.42\linewidth}*{3}{>{\centering\arraybackslash}X}@{}}
\toprule
Setting & RoboTwin main & RoboTwin ablation & Real-robot adaptation \\
\midrule
\multicolumn{4}{@{}l}{\emph{Training budget}} \\
Initialization & Wan weights & Wan weights & RoboTwin main \\
Optimizer updates & 50,000 & 30,000 & 5,000 \\
Effective batch size & 16 & 8 & 16 \\
LR warm-up (updates) & 500 & 500 & 200 \\
Fusion and ROI start ($k_{\mathrm{fuse}}$) & 10,000 & 10,000 if enabled & 0 \\
\midrule
\multicolumn{4}{@{}l}{\emph{Video and noise schedule}} \\
Camera views & \multicolumn{3}{l@{}}{3} \\
Spatial size & \multicolumn{3}{l@{}}{$192\times256$} \\
History $+$ future frames & \multicolumn{3}{l@{}}{$9+48$} \\
Noise levels per branch & \multicolumn{3}{l@{}}{1,000} \\
Wan schedule shift & \multicolumn{3}{l@{}}{5} \\
Recent-history noise index & \multicolumn{3}{l@{}}{950 ($\sigma \approx 0.208$)} \\
\midrule
\multicolumn{4}{@{}l}{\emph{Optimization}} \\
Optimizer & \multicolumn{3}{l@{}}{AdamW} \\
Weight decay & \multicolumn{3}{l@{}}{0.01} \\
Gradient norm cap per side & \multicolumn{3}{l@{}}{1.0} \\
Mixed precision & \multicolumn{3}{l@{}}{BF16} \\
LoRA rank per DiT & \multicolumn{3}{l@{}}{64} \\
LR schedule & \multicolumn{3}{l@{}}{Constant after warm-up} \\
Peak LR, both DiTs & \multicolumn{3}{l@{}}{$5\times10^{-5}$} \\
Peak LR, DPT head & \multicolumn{3}{l@{}}{$5\times10^{-5}$} \\
Peak LR, action encoders & \multicolumn{3}{l@{}}{$10^{-4}$} \\
Peak LR, fusion and ROI & \multicolumn{3}{l@{}}{$10^{-4}$} \\
\midrule
\multicolumn{4}{@{}l}{\emph{Loss coefficients}} \\
Depth flow matching ($\lambda_d$) & \multicolumn{3}{l@{}}{1.0} \\
RGB flow matching ($\lambda_r$) & \multicolumn{3}{l@{}}{1.0} \\
DPT ($\lambda_{\mathrm{DPT}}(\sigma_d)$) & \multicolumn{3}{l@{}}{$0.2+0.8(1-\sigma_d)^2$} \\
ROI ($\lambda_{\mathrm{ROI}}$) & \multicolumn{3}{l@{}}{1.0} \\
\bottomrule
\end{tabularx}
\end{table}

\section{Interaction ROI Construction}
\label{sec:supp_roi}
We construct a binary ROI mask for each head-camera frame from the recorded RGB video and synchronized end-effector poses.
Point tracks identify motion in the image, and the end-effector poses localize the manipulation site.
\Cref{fig:roi_construction} illustrates the pipeline on RoboTwin.

\subsection{Motion Region}
We use point tracks from overlapping video windows to build a binary motion mask for each frame.

\noindent\textbf{Track grid points.} We use CoTracker3~\cite{karaev2025cotracker3} to track points spaced 5 pixels apart on a $240\times320$ grid. We use 2-second windows with a 1-second stride and enable backward tracking.

\noindent\textbf{Select moving tracks.} A track qualifies for scoring if its point is visible in both frames of at least five pairs of adjacent frames. We average its displacement over all such pairs and keep tracks that score above the mean of the qualifying tracks in the same window.

\noindent\textbf{Merge points for each frame.} 
For each frame, we collect the visible points from the selected tracks in all windows that cover that frame. Points that fall on the same pixel are counted once.

\noindent\textbf{Form the motion mask.} We keep a point if at least three other points lie within 8 pixels. We then dilate the remaining points with a disk of radius 3 pixels to obtain the binary motion mask.

\subsection{End-Effector Region}
The end-effector region limits the final ROI to the area around the grippers. On RoboTwin, we construct this region from the recorded end-effector poses.

\noindent\textbf{Define a 3D neighborhood around each gripper.} Each ellipsoid moves and rotates with its end effector. Its semi-axis lengths are $(0.18,0.12,0.12)$ m, and its center is offset by $(0.08,0,0)$ m in the local end-effector frame.

\noindent\textbf{Project both ellipsoids into the head-camera view.} Using the fixed camera calibration from the RoboTwin Aloha setup, we mark a pixel if its camera ray intersects either ellipsoid.

For Cobot Magic, we use the recorded poses to locate each end effector in the overhead image and mark the pixels within a fixed radius of either location (\cref{fig:supp_real_roi}).

\subsection{Mask Refinement and Training Targets}
We combine the motion and end-effector regions into a binary ROI mask $M_t$ for each frame $t$. During training, we turn these masks into soft targets on the depth DiT token grid.

\noindent\textbf{Intersect the two regions.} We keep a pixel only if it lies in both the motion mask and the end-effector region for the same frame.

\noindent\textbf{Clean up each frame.} On the $240\times320$ grid, we remove connected components smaller than 200 pixels and fill enclosed holes of up to 100 pixels. We use $5\times5$ morphological closing to close small gaps, then fill small holes again.

\noindent\textbf{Smooth the masks over time.} We keep a pixel if it appears in at least two of the previous, current, and next masks, repeating the boundary mask at the start and end of the video. We then intersect the result with the current frame's end-effector region and remove components smaller than 200 pixels again.

\noindent\textbf{Align the masks to the training tokens.} We resize the binary masks to $192\times256$ and take their pixel-wise union within each group of four future frames. We average-pool each union to the $12\times16$ depth token grid so that each value in $\bar M$ gives the fraction of pixels in that token's region covered by the ROI.

For the RoboTwin ROI metrics, we use the per-frame reference masks $M_t$ (\cref{sec:supp_video_protocol}).

\section{RoboTwin Evaluation Details}
\label{sec:supp_video_protocol}

\subsection{Baseline Adaptation and Rollout}
For the main comparison, all methods use the same RoboTwin training split and are trained for 50,000 optimizer updates. 
We evaluate them on the same 100 validation trajectories. 
GRIPWorld conditions on the absolute end-effector positions, XYZ Euler angles, and gripper values of both arms. 
We normalize the positions using dataset quantiles.

We extend IRASim to jointly generate three views, retain its single-frame visual conditioning.
We adapt the SVD-based Ctrl-World model to RoboTwin while retaining its sparse visual history.
For BWM, we fine-tune its Wan2.2 backbone and action encoder, keeping its fixed initial frame and recent visual history.
We fine-tune Cosmos-Predict2.5 from the official video-to-world checkpoint.

Each method starts with the reference observations required by its history interface.
We roll out each method under the recorded controls using its own prediction horizon and feed its predictions back as observations. 
We score the generated frames at $192\times256$ per view, excluding any frames generated for tail padding.

\subsection{Metrics}
Global scores average the three camera views within each trajectory and then average across trajectories.
PSNR pools squared RGB error over the trajectory, while SSIM and AlexNet LPIPS average frame-level scores.
For depth agreement, we uniformly sample up to 40 frames per trajectory and view, estimate depth with frozen Depth Anything V2 Small, and compute AbsRel and $\delta_1$ after median scale alignment.

For ROI metrics, we score all methods using the same head-view reference masks $M_t$.
The mask value $M_t(p)$ is 1 inside the ROI and 0 elsewhere.
Let $I_t(p)$ and $\widehat I_t(p)$ denote the reference and predicted RGB vectors at head-view pixel $p$ in frame $t$, scaled to $[-1,1]$.
We pool squared error over the ROI pixels and all three channels across the trajectory:
\[
\begin{aligned}
\mathrm{MSE}_{\mathrm{ROI}}
    &= \frac{\sum_{t,p}M_t(p)\lVert\widehat I_t(p)-I_t(p)\rVert_2^2}
            {3\sum_{t,p}M_t(p)},\\
\text{ROI-PSNR}
    &= 10\log_{10}\frac{4}{\max(\mathrm{MSE}_{\mathrm{ROI}},10^{-12})}.
\end{aligned}
\]

\begin{samepage}
For ROI-SSIM and ROI-LPIPS, we first compute a spatial score map $S_t$ from each full image pair.
For each metric, $\Omega_t$ is the set of pixels $p$ with $M_t(p)=1$ and a valid score $S_t(p)$.
Let $\mathcal T$ be the set of frames with at least one such pixel.
Both metrics average the ROI scores per frame, then weight those frames equally:
\[
\frac{1}{|\mathcal T|}
\sum_{t\in\mathcal T}\frac{1}{|\Omega_t|}
\sum_{p\in\Omega_t} S_t(p).
\]
For SSIM, only pixels whose $7\times7$ window fits inside the image are valid.
For ROI-AbsRel and ROI-$\delta_1$, we reuse the full-frame depth scale alignment and evaluate only valid depth pixels inside the ROI.
\end{samepage}

The WorldArena-derived metrics use MUSIQ for image quality, full-frame DINO features for consistency, and RAFT for motion statistics.
$\Delta$Flow and $\Delta$Dyn are absolute differences from the reference statistics.
Trajectory accuracy compares SAM3-tracked gripper motion in the predicted and reference head-view videos after temporal alignment.

\subsection{Inference Efficiency}
We time full rollouts on one NVIDIA RTX PRO 6000 Blackwell Server Edition GPU at batch size one, using three $192\times256$ views and 50 denoising steps per window.
Each method uses its native horizon. The main comparison uses BF16.
We repeat timing three times over five validation trajectories after warm-up.
Timing includes encoding, denoising, decoding, autoregressive updates, and transfer to CPU.
FPS counts the three synchronized views together as one time step.
\Cref{tab:supp_efficiency} reports throughput, prediction horizons, and peak GPU memory.

\begin{table}[htbp]
\centering
\small
\caption{\textbf{Full-rollout efficiency.} Throughput includes repeat-level standard deviation. Memory is peak allocated GPU memory.}
\label{tab:supp_efficiency}
\setlength{\tabcolsep}{4pt}
\begin{tabular}{@{}lrrr@{}}
\toprule
Method & FPS & Horizon & Memory (GiB) \\
\midrule
IRASim & $2.293\pm0.0033$ & 15 & 4.267 \\
Ctrl-World & $1.123\pm0.0002$ & 4 & 5.464 \\
BWM & $6.563\pm0.0137$ & 72 & 11.515 \\
Cosmos-Predict2.5 & $2.389\pm0.0025$ & 12 & 20.738 \\
GRIPWorld & $5.695\pm0.0106$ & 48 & 15.373 \\
\bottomrule
\end{tabular}
\end{table}

\begin{table}[htbp]
\centering
\small
\caption{\textbf{Matched efficiency of ablations.} All variants use nine history frames and a 48-frame horizon.}
\label{tab:supp_ablation_efficiency}
\begin{tabular}{@{}lrrr@{}}
\toprule
Variant & FPS & Mean rollout time (s) & Memory (GiB) \\
\midrule
RGB-only & 6.252 & 24.472 & 11.246 \\
RGB + Depth & 5.707 & 26.809 & 15.370 \\
w/o $\mathcal L_{\mathrm{ROI}}$ & 5.687 & 26.904 & 15.370 \\
w/o $\mathcal L_{\mathrm{DPT}}$ & 5.653 & 27.068 & 15.373 \\
Full & 5.707 & 26.811 & 15.373 \\
\bottomrule
\end{tabular}
\end{table}

In the matched ablation (\cref{tab:supp_ablation_efficiency}), adding the depth branch and fusion path increases elapsed time by 9.6\% and peak allocated memory by 4.13 GiB relative to RGB-only.
All depth-enabled variants use the same feature path during RGB inference.

\Needspace{24\baselineskip}
\titlespacing*{\subsection}{0pt}{3pt}{2pt}
\section{Real-World Robot Evaluation Details}
\label{sec:supp_real_protocols}

\subsection{Robot Platform and Data}
\begin{wrapfigure}{r}{.21\textwidth}
\centering
\captionsetup{font=footnotesize,skip=5pt}
\includegraphics[width=\linewidth]{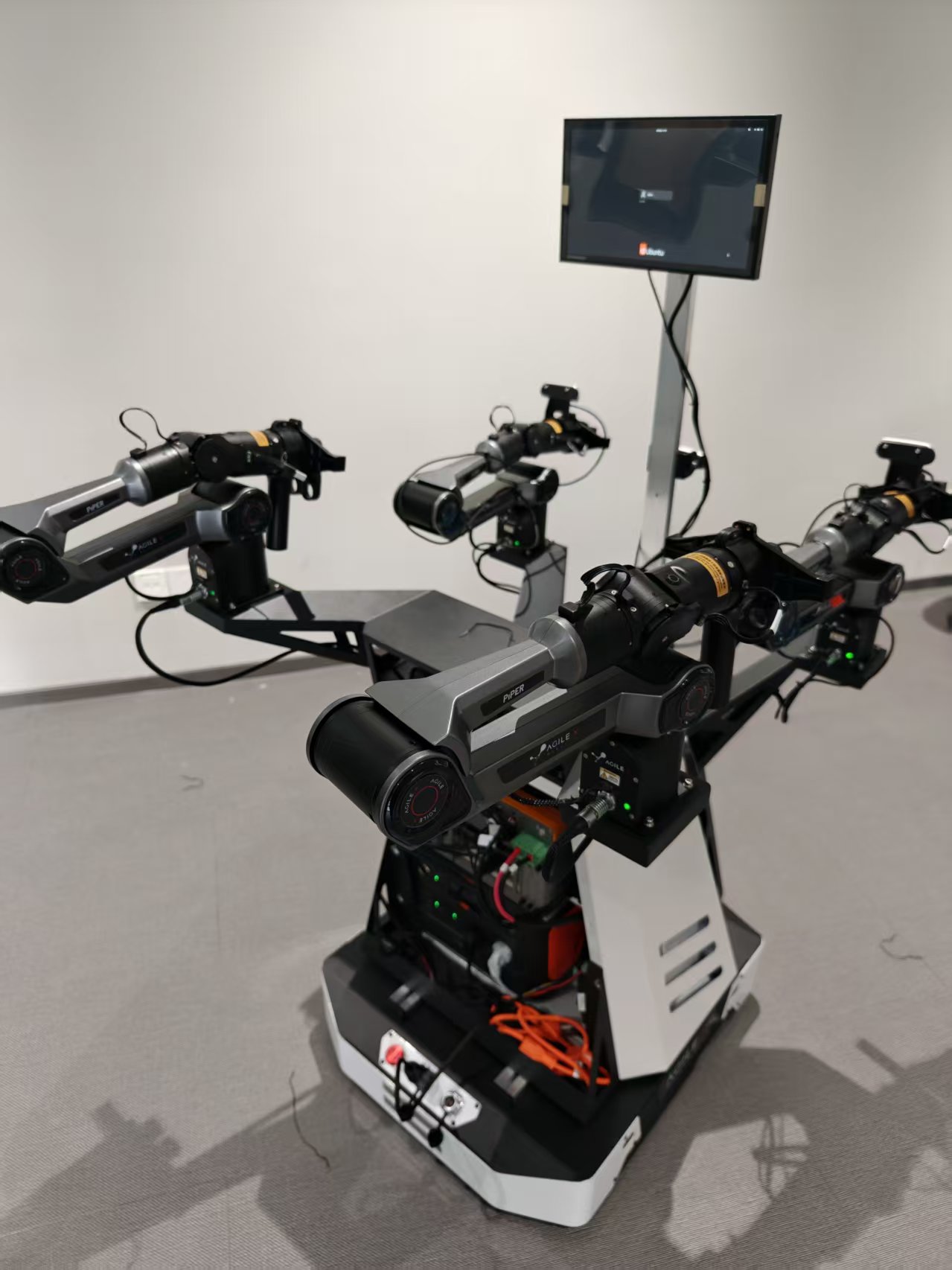}
\caption{The Cobot Magic platform used in our real-world experiments.}
\label{fig:supp_cobot_magic}
\end{wrapfigure}
The Cobot Magic platform (\cref{fig:supp_cobot_magic}) has four arms.
Human operators use two leader arms to control two follower arms equipped with grippers.
We record one overhead RGB view, two wrist RGB views, and arm and gripper states synchronously at 20 Hz.

The five tasks are to lift and hold the red block, wipe the target area with the cloth in contact, actuate the switch, pull the drawer open, and place and release the green bottle in the target container.
We adapt all world models on the same 250 demonstrations from these tasks, using $192\times256$ RGB frames.
Each model retains its native conditioning interface.

\begin{figure}[htbp]
\centering
\includegraphics[width=.70\linewidth]{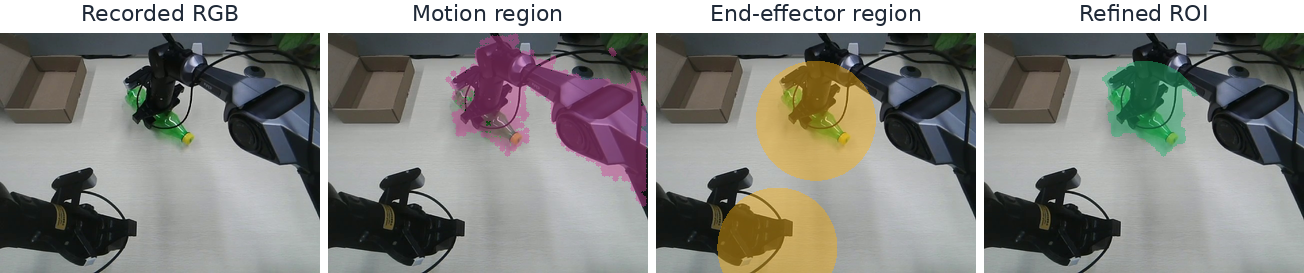}
\caption{\textbf{Interaction ROI construction on Cobot Magic.} The panels show the recorded overhead RGB frame, the motion mask, the end-effector region, and the refined interaction ROI.}
\label{fig:supp_real_roi}
\end{figure}

For GRIPWorld, we generate normalized relative inverse-depth pseudo-labels with Video Depth Anything Large and construct ROI masks for the overhead view.
We use a fitted projection for each arm to locate its end effector in the overhead image.
The end-effector region is the union of two disks centered at the projected locations, each with a radius of 120 pixels at the original $480\times640$ resolution.
We intersect this region with the motion mask and refine the result as described in~\cref{sec:supp_roi}.
\Cref{fig:supp_real_roi} shows how the end-effector region restricts the motion mask to the manipulation site.

\subsection{Closed-Loop Policy Evaluation}
We use a fixed $\pi_{0.5}$~\cite{black2025pi05} policy checkpoint fine-tuned on real-robot demonstrations. We run the same checkpoint on the physical robot and in each world model to compare task success rates.
At each call, the policy takes three RGB views and a 14-dimensional vector of joint and gripper states and outputs a chunk of eight joint and gripper targets.

Each simulated trial starts from recorded observations and robot state.
We use forward kinematics to convert the joint targets to end-effector commands for the world model.
For each action chunk, we run as many native prediction windows as needed and repeat the last action to pad a short window, keeping only the frames for unpadded actions (the first eight of 48 for GRIPWorld and all eight from two successive calls for Ctrl-World).
After the chunk, the next policy call receives the last retained frame from each view and uses the final commanded joint and gripper target as its proprioceptive state under an ideal-execution assumption.
On the physical robot, the next policy call uses fresh camera observations and measured proprioception.

We manually review the videos generated by the world models to judge whether each simulated trial succeeds. We compute success rates from 20 trials per task in each environment.
Across the five tasks, we compare the simulated and physical success rates using mean absolute error in percentage points, Pearson correlation, and Spearman correlation with average ranks for ties.

\subsection{Policy Fine-Tuning with Synthetic Observations}
We divide the 250 demonstrations into two fixed halves at the trajectory level.
The 50\% real-data baseline uses one half, and the 100\% real-data reference uses both.
Each of the five mixed conditions combines the same real half with synthetic RGB observations for the other half, using a different world model for each condition.

For each replaced trajectory, the world model generates RGB observations from the recorded controls and visual context.
The trajectory retains its original language, state, and action labels.
All seven conditions start from the same $\pi_{0.5}$ checkpoint and share the fine-tuning schedule.
We train for 10,000 updates with an effective batch size of eight, a 1,000-step warm-up, a peak learning rate of $5\times10^{-5}$, and a final rate of $5\times10^{-6}$.

We evaluate each fine-tuned policy on the physical robot for 20 trials per task.
We report the average of the five task success rates with equal weight.

\end{document}